\documentclass{article} 
\usepackage{iclr2027_conference,times}
\usepackage{inconsolata}

\usepackage{xcolor}
\definecolor{darkpurple}{RGB}{75,0,130}
\DeclareRobustCommand{\rebuttaladd}[1]{{\normalcolor#1}}
\definecolor{relativegain}{RGB}{48,104,166}
\definecolor{relativeloss}{RGB}{190,74,68}
\definecolor{relativeneutral}{RGB}{105,105,105}
\newcommand{\relgain}[1]{\hspace{0.08em}\raisebox{0.12ex}{\scalebox{0.70}{\textcolor{relativegain}{#1}}}}
\newcommand{\relloss}[1]{\hspace{0.08em}\raisebox{0.12ex}{\scalebox{0.70}{\textcolor{relativeloss}{#1}}}}
\newcommand{\relgaincompact}[1]{\hspace{0.02em}\raisebox{0.12ex}{\scalebox{0.54}{\textcolor{relativegain}{#1}}}}
\newcommand{\rellosscompact}[1]{\hspace{0.02em}\raisebox{0.12ex}{\scalebox{0.54}{\textcolor{relativeloss}{#1}}}}
\newcommand{\relneutralcompact}[1]{\hspace{0.02em}\raisebox{0.12ex}{\scalebox{0.54}{\textcolor{relativeneutral}{#1}}}}
\usepackage[colorlinks=true,citecolor=darkpurple,linkcolor=darkpurple,urlcolor=darkpurple]{hyperref}
\usepackage{url}
\usepackage{amsmath,amsfonts,bm,mathtools,amsthm,amssymb}
\usepackage{enumitem} 
\usepackage{booktabs}
\usepackage{float}
\newsavebox{\errorpanelbox}
\newlength{\errorpanelheight}
\usepackage{stfloats}
\usepackage{wrapfig}
\usepackage{wrapstuff}
\usepackage{algorithm}
\usepackage{algorithmic}
\newcommand{\manualfigurecaptiongap}{\par\nointerlineskip\vspace{5pt}\noindent}
\newcommand{\standardfigurecaptiongap}{\par\nointerlineskip\vspace{2pt}}
\usepackage{zref-clever} 
\zcsetup{cap,nameinlink}
\zcLanguageSetup{english}{type=equation,Name-sg=Eq.,name-sg=Eq.,Name-pl=Eqs.,name-pl=Eqs.}
\zcLanguageSetup{english}{type=theorem,Name-sg=Thm.,name-sg=Thm.,Name-pl=Thms.,name-pl=Thms.}
\zcLanguageSetup{english}{type=proposition,Name-sg=Prop.,name-sg=Prop.,Name-pl=Props.,name-pl=Props.}
\zcLanguageSetup{english}{type=lemma,Name-sg=Lem.,name-sg=Lem.,Name-pl=Lems.,name-pl=Lems.}
\zcLanguageSetup{english}{type=corollary,Name-sg=Cor.,name-sg=Cor.,Name-pl=Cors.,name-pl=Cors.}
\zcLanguageSetup{english}{type=definition,Name-sg=Def.,name-sg=Def.,Name-pl=Defs.,name-pl=Defs.}
\zcLanguageSetup{english}{type=remark,Name-sg=Rem.,name-sg=Rem.,Name-pl=Rems.,name-pl=Rems.}
\zcLanguageSetup{english}{type=example,Name-sg=Ex.,name-sg=Ex.,Name-pl=Exs.,name-pl=Exs.}
\zcLanguageSetup{english}{type=problem,Name-sg=Prob.,name-sg=Prob.,Name-pl=Probs.,name-pl=Probs.}
\zcLanguageSetup{english}{type=section,Name-sg={§},name-sg={§},Name-pl={§§},name-pl={§§}}
\zcLanguageSetup{english}{type=subsection,Name-sg={§},name-sg={§},Name-pl={§§},name-pl={§§}}
\zcLanguageSetup{english}{type=appendix,Name-sg=App.,name-sg=App.,Name-pl=Apps.,name-pl=Apps.}

\newcommand{\mydots}{%
  \ifmmode
    \mathord{.}\mkern-1mu\mathord{.}\mkern-1mu\mathord{.}%
  \else
    .\kern-0.1em.\kern-0.1em.%
  \fi
}
\newcommand{\mycdots}{%
  \ifmmode
    \mathord{\raisebox{0.45ex}{\ensuremath{\mydots}}}\mkern2mu%
  \else
    \raisebox{0.45ex}{.\kern-0.1em.\kern-0.1em.}\kern0.1em%
  \fi
}

\AtBeginDocument{%
  \renewcommand{\cdots}{\mycdots}%
  \renewcommand{\ldots}{\mydots}%
}

\title{InstantWAM: Instant World Action Model via Asymmetric One-Step Decoding}

\author{%
  Guiyi Wu\\
  Zhejiang University\\
  \href{mailto:3230101731@zju.edu.cn}{\texttt{3230101731@zju.edu.cn}}
  \And
  Siyuan Xu\thanks{Corresponding author.}\\
  The Chinese University of Hong Kong, Shenzhen\\
  \href{mailto:siyuanxu26@cuhk.edu.cn}{\texttt{siyuanxu26@cuhk.edu.cn}}
}
\hypersetup{pdfauthor={Guiyi Wu, Siyuan Xu}}

\iclrfinalcopy
\begin{document}

\raggedbottom
\setlength{\parfillskip}{0pt plus 0.32\linewidth}

\maketitle
\lhead{Accepted as a conference paper at ICLR 2027}

\begin{abstract}
World Action Models (WAMs) regenerate every action plan from noise, even though much of the next plan was already predicted at the previous replan. This redundancy wastes computation and ignores the temporal structure of closed-loop control. We introduce \textbf{InstantWAM}, built on a simple asymmetric principle: generate the first plan from scratch, then iteratively update the already-in-motion future. InstantWAM carries the unexecuted suffix into the next planning window as a persistent generative state, perturbs it back onto the pretrained flow, and corrects it with a single observation-conditioned evaluation. The WAM's own action attention determines how long the inherited future remains useful. Repeated multi-step generation thereby reduces to single-step decoding without any training or modification to the frozen model. InstantWAM reduces average network function evaluations from 10 to 1.62, delivering $3.19\times$ faster planner calls and $2.47\times$ faster episode-level planning. On RoboTwin, it achieves 91.27\% success versus 91.83\% for 10-step FastWAM; on LIBERO, it reaches 95.75\%. The future should not be discarded at every replan, but carried forward and incrementally updated.
\end{abstract}

\begin{flushright}
\emph{``The end is where we start from.''}\\
---T. S. Eliot, \emph{Little Gidding}
\end{flushright}

\section{Introduction}
\label{sec:intro}

\begin{wrapfigure}[18]{r}{0.58\textwidth}
    \vspace{-0.45\baselineskip}
    \centering
    \includegraphics[width=\linewidth]{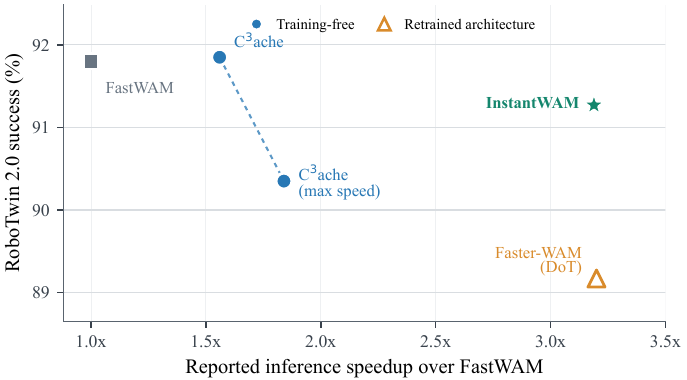}
    \standardfigurecaptiongap
    \footnotesize
    \caption{\raggedright Published RoboTwin~2.0 accuracy--efficiency trade-offs
    \citep{zhao2026c3ache,ma2026fasterdot}. Horizontal
    positions use each source's reported speedup over its FastWAM reference;
    marker fill distinguishes training-free accelerators from retrained models.}
    \label{fig:intro-efficiency}
    \vspace{-0.35\baselineskip}
\end{wrapfigure}

World Action Models (WAMs) are designed to predict the future, yet their action decoders discard that future at every replan. Recent WAMs learn visual and action futures jointly \citep{zhou2026tau0wm,liu2026oawam}; FastWAM removes the visual rollout at test time while preserving the benefits of world-model pretraining \citep{yuan2026fastwam}. Yet its action decoder still restarts from independent Gaussian noise and spends ten network function evaluations (NFEs) rebuilding a complete plan at every query. Once video generation disappears, repeated action generation becomes the bottleneck.

We call this assumption \emph{symmetric decoding}: the first plan and every subsequent plan are treated as identical generation problems. Closed-loop control is not symmetric. Chunking policies predict overlapping plans but execute only a prefix before replanning \citep{zhao2023act,chi2023diffusion,black2025rtc}. After $H$ actions, the unexecuted suffix already predicts part of the next plan. The first plan must be generated; thereafter, the future only needs to be updated. Restarting from noise discards both a valid prediction and the computation that produced it.

Based on this principle, we introduce \textbf{InstantWAM}, which reorganizes WAM inference into an asymmetric process: full decoding once, followed by one-step decoding thereafter. Instead of treating an action chunk as a disposable output, InstantWAM carries its unexecuted suffix across replans as a persistent generative state. The previous prediction becomes the starting point for the subsequent future.

InstantWAM realizes this idea without retraining. It aligns the unused suffix with the new planning window, perturbs it back onto an intermediate state of the pretrained flow, and applies a single correction conditioned on the latest observation. The frozen WAM's own action attention reveals how long the inherited future remains coherent, providing a natural criterion for when to refresh it. Thus, the same model that predicts the plan also determines the persistence of that prediction.

This approach differs from training-based one-step policies, which alter the learned transport \citep{zhang2024flowpolicy,li2026ofp,geng2025meanflow}, and from learned warm starts or sequential flows, which add a source predictor or posterior transport \citep{scholz2025warm,huang2026sequential}. InstantWAM learns neither: it reuses the future already produced by the frozen WAM. Its speedup comes not from approximating a new plan more aggressively, but from avoiding a generation problem that has already been partly solved.

\begin{figure*}[t]
    \centering
    \includegraphics[width=0.95\textwidth]{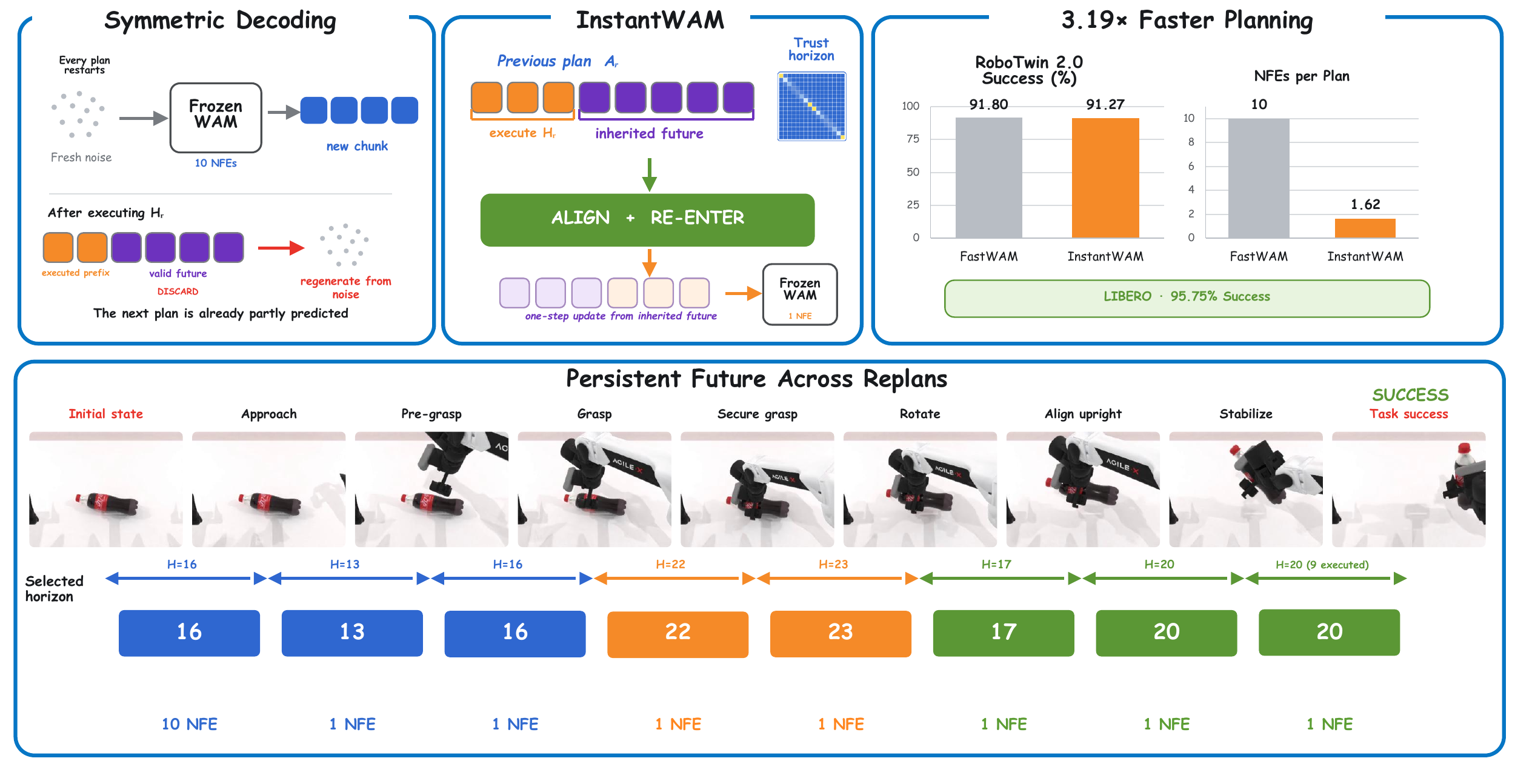}
    \vspace{-0.35\baselineskip}
    \footnotesize
    \caption{InstantWAM decodes the first plan with the frozen WAM, carries the
    unexecuted suffix forward as a persistent generative state, and updates it
    in one NFE at each subsequent replan. Native action attention sets the reuse
    horizon. This asymmetric schedule reduces average decoding cost from 10 to
    1.62 NFEs while retaining FastWAM-level success.}
    \label{fig:method-overview}
\end{figure*}

InstantWAM reduces the average decoding cost from 10 to 1.62 NFEs and delivers
$3.19\times$ faster planner calls. On RoboTwin, it achieves 91.27\% success,
nearly matching the 91.83\% of 10-step FastWAM; on LIBERO, it reaches 95.75\%.
As \zcref{fig:intro-efficiency} shows, this places InstantWAM on a stronger
accuracy--efficiency frontier than existing FastWAM accelerators while requiring
no retraining.

In summary, we make three contributions:
\begin{itemize}[leftmargin=2em,itemsep=0pt,topsep=1pt,parsep=0pt]
    \item We identify symmetric decoding as a hidden inefficiency in WAMs and
    formulate asymmetric decoding: generate the first plan, then update the
    future already in motion.
    \item We introduce InstantWAM, which turns the unexecuted plan into a
    persistent generative state and updates it in one step using a frozen WAM.
    \item We show that this change yields a $3.19\times$ planning speedup while
    preserving multi-step-level performance on RoboTwin and LIBERO.
\end{itemize}

\section{Related Work}
\label{sec:related-work}

\paragraph{World action models and inference acceleration.}
World-model policies connect visual prediction with robot control
\citep{zhou2024robodreamer,hu2024videoprediction}; WAMs further couple video and
action generation \citep{zhu2025unifiedworld,li2025unifiedvideoaction,
ye2026worldaction,zhou2026tau0wm,liu2026oawam}. FastWAM removes test-time video
rollout, while newer accelerators cache cross-chunk residuals, sparsify future
conditioning, or shorten the action module
\citep{yuan2026fastwam,zhao2026c3ache,oi2026actioncache,
zhao2026fasterfuture,ma2026fasterdot}.
They reduce each decode; InstantWAM instead decodes fully once, then updates the
predicted future.

\paragraph{Generative action policies and one-step decoding.}
Diffusion and flow policies iteratively refine action chunks
\citep{ho2020ddpm,song2021ddim,lipman2023flow,zhao2023act,
chi2023diffusion,liu2023rectified}. Fast solvers reduce integration steps
\citep{lu2022dpmsolver}, while consistency, distillation, flow-map, and shortcut
objectives learn long updates \citep{song2023consistency,salimans2022progressive,
boffi2024flowmap,frans2025shortcut}. Robot policies adapt these objectives through
consistency training or self-distillation \citep{zhang2024flowpolicy,li2026ofp,
geng2025meanflow,ahmed2026trajectory}.
\rebuttaladd{\citet{sujit2026onestep} find that a single Euler step can match
multi-step success rates for several large flow-matching policies. We study
how to initialize that step when replanning from a previously predicted action
chunk.}

\paragraph{Warm starts and sequential generative inference.}
Warm-start diffusion learns context-conditioned sources; Sequential Flow Matching
learns posterior-to-predictive transport for streams
\citep{scholz2025warm,huang2026sequential}.
\rebuttaladd{Falcon \citep{chen2025falcon} caches intermediate denoising states
and resumes denoising under the current observation. RTI-DP \citep{duan2025rtidp}
initializes truncated diffusion directly from the aligned previous plan, leaving
execution horizon selection and adaptation to flow matching open. InstantWAM
re-noises the aligned action endpoint to re-enter the pretrained flow at its last
nonzero timestep, then updates the plan with a single velocity-field evaluation
conditioned on the latest observation.}

\paragraph{Adaptive execution horizons.}
PACE uses action geometry, dynamic horizon prediction learns a refresh rule, and
AutoHorizon derives boundaries from attention
\citep{nie2026pace,zhao2026dehp,wang2026vla_limits}. InstantWAM ties horizon
selection to reuse: attention locates a reliable handover within the inherited
suffix and thereby sets the reused state's lifetime.

\section{Preliminaries}
\label{sec:prelim}
\subsection{Action Chunking and Receding-Horizon Control}
Given observation $\mathbf{o}_t$, an action-chunking policy predicts
\citep{zhao2023act,chi2023diffusion}
\begin{equation}
    \mathbf{a}_t
    = (a_t,a_{t+1},\ldots,a_{t+T-1})
    \in \mathbb{R}^{T\times d_a},
\end{equation}
where $T$ is the prediction horizon and $d_a$ the action dimension. Under
receding-horizon control, the robot executes a prefix of $H\leq T$ actions and
then replans. Larger $H$ reduces policy queries and preserves open-loop
coherence; smaller $H$ admits earlier observation-conditioned correction.

\subsection{Flow-Based Action Generation}
We consider a WAM action decoder trained by flow matching \citep{lipman2023flow}.
Conditioned on $\mathbf{o}_t$, its velocity field
$v_\theta(\mathbf{x}_\tau,\tau;\mathbf{o}_t)$ transports Gaussian noise at
$\tau=1$ toward actions at $\tau=0$. With
$1=\tau_K>\cdots>\tau_0=0$, the $K$-step Euler solver evolves noise as follows:
\begin{align}
    \mathbf{x}_1&=\boldsymbol{\epsilon},
    \quad \boldsymbol{\epsilon}\sim\mathcal{N}(\mathbf{0},\mathbf{I}),\\
    \mathbf{x}_{\tau_{k-1}}&=\mathbf{x}_{\tau_k}
    +(\tau_{k-1}-\tau_k)
      v_\theta(\mathbf{x}_{\tau_k},\tau_k;\mathbf{o}_t).
\end{align}
Each velocity evaluation is one NFE; a $K$-step solver therefore spends $K$
NFEs to produce $\widehat{\mathbf a}_t=\mathbf{x}_0$. A one-step update from noise
must span the whole path although the learned field is local along its transport
\citep{liu2023rectified,bansal2026straightness}.

\section{InstantWAM: Asymmetric One-Step Decoding}
\label{sec:method}

Standard WAM inference is symmetric across replanning rounds: every action
chunk is initialized from noise and decoded with the same multi-step solver,
even though consecutive chunks describe largely overlapping futures.
InstantWAM breaks this symmetry. It fully decodes only the first plan and treats
its unexecuted suffix as a persistent generative state in action space. At each
subsequent replan, InstantWAM aligns this state with the new planning window,
re-enters the pretrained flow at an intermediate timestep, and updates it under
the latest observation with one network evaluation. The WAM's native action
attention determines how long the inherited future remains useful.

\subsection{Persistent Future State}
\label{subsec:temporal-prior}

Consecutive replanning rounds do not predict independent trajectories. Let the
WAM produce the length-$T$ chunk
$\widehat{\mathbf A}_r=(\hat a_{r,0},\hat a_{r,1},\ldots,\hat a_{r,T-1})$ at
round $r$. After the robot executes the first $H_r$ actions, the suffix
$(\hat a_{r,H_r},\ldots,\hat a_{r,T-1})$ still describes the future of the
same unfolding trajectory. InstantWAM therefore carries the predicted future
itself across rounds. We align this suffix with the new planning window using
the shift-and-pad operator $\mathcal S_{H_r}$:
\begin{equation}
\label{eq:shift-prior}
    \bar{\mathbf A}_{r+1}
    = \mathcal S_{H_r}(\widehat{\mathbf A}_r)
    = \left(
    \hat a_{r,H_r},\ldots,\hat a_{r,T-1},
    \underbrace{\hat a_{r,T-1},\ldots,\hat a_{r,T-1}}_{H_r\ \mathrm{times}}
    \right).
\end{equation}
We call $\bar{\mathbf A}_{r+1}$ the \emph{temporal action prior}: the previous
future realigned to the present and awaiting correction under new evidence.

Let
$\mathbf A_r^\star=(a_{r,0}^\star,\ldots,a_{r,T-1}^\star)$ denote the reference
chunk produced by the standard full flow under the observation at round $r$.
Over the full $T$-step chunk, let $e_r$ denote previous-prediction error,
$\Delta_r(H_r)$ shifted-reference drift, and $D_{r+1}$ the resulting prior
mismatch, all under one RMS norm; formal definitions are given in
\zcref{app:proofs}.\looseness=-1

\paragraph{Temporal consistency.}
Because shifting and padding are linear, the next prior satisfies the
deterministic full-chunk bound
\begin{equation}
\label{eq:overlap-bound}
    D_{r+1}\leq \kappa_{H_r}e_r+\Delta_r(H_r),
    \qquad \kappa_{H_r}\leq\sqrt{H_r+1}.
\end{equation}
Here $\kappa_{H_r}$ accounts for replicating the final action in the padded
tail, while $\Delta_r(H_r)$ includes the complete shifted-reference mismatch.
The inherited prior is therefore not an arbitrary warm start, but a state with
an explicit temporal correspondence to the new planning window.\looseness=-1

\subsection{Re-entering the Pretrained Flow}
\label{subsec:start-closer}

\rebuttaladd{The aligned plan $\bar{\mathbf A}_{r+1}$ estimates a clean action
endpoint. Along the linear training path, a clean endpoint $\mathbf a$ induces
a conditional mean of $(1-\sigma)\mathbf a$ at flow time $\sigma$. Supplying
$\bar{\mathbf A}_{r+1}$ directly to the frozen velocity field at that time
shifts the input center by $\sigma\bar{\mathbf A}_{r+1}$ even if the inherited
plan is exact. InstantWAM matches both the center and the covariance prescribed
by the re-entry timestep by sampling}
\begin{equation}
\label{eq:noisy-prior}
    \mathbf X_{\sigma,r+1}
    = (1-\sigma)\bar{\mathbf A}_{r+1}
    + \sigma\boldsymbol\epsilon_r,
    \qquad
    \boldsymbol\epsilon_r\sim\mathcal N(\mathbf 0,\mathbf I),
\end{equation}
where $\sigma\in(0,1)$ trades temporal inheritance for correction.
Let
$\mathbf Y_{\sigma,r+1}^\star=(1-\sigma)\mathbf A_{r+1}^\star+
\sigma\boldsymbol\epsilon_r$ be the linear reference constructed with the same
Gaussian realization, and let $\mathbf X_{\sigma,r+1}^\star$ be the
actual intermediate state of the standard full-flow trajectory. We use
$\eta_{\sigma,r+1}\coloneqq\|\mathbf Y_{\sigma,r+1}^\star-
\mathbf X_{\sigma,r+1}^\star\|_{\mathrm{RMS}}$ for the interpolation defect.

\paragraph{Shared-noise attenuation.}
Over the full chunk, the shared noise cancels exactly; a triangle inequality
then relates the warm state to the actual full-flow state:
\begin{align}
\left\|\mathbf X_{\sigma,r+1}-
\mathbf Y_{\sigma,r+1}^\star\right\|_{\mathrm{RMS}}
&=(1-\sigma)D_{r+1},
\label{eq:shared-noise-identity}\\
\left\|\mathbf X_{\sigma,r+1}-
\mathbf X_{\sigma,r+1}^\star\right\|_{\mathrm{RMS}}
&\leq(1-\sigma)D_{r+1}+\eta_{\sigma,r+1}.
\label{eq:true-intermediate-bound}
\end{align}

The inherited discrepancy is therefore attenuated before the WAM is queried.
Temporal inheritance shortens the transport required at the new round:
InstantWAM does not ask one evaluation to generate an action chunk from noise,
but only to correct a future whose coarse structure has already been produced.
It thereby reuses the pretrained flow without learning a new source distribution
\citep{scholz2025warm,huang2026sequential} at test time.

\subsection{One-Step Decoding and Its Stability}
\label{subsec:one-step}

Once the inherited future has re-entered the intermediate flow state, only the
remaining transport must be evaluated. Conditioned on the new observation
$\mathbf o_{r+1}$, the pretrained WAM performs one frozen endpoint update,
\begin{equation}
\label{eq:one-step-update}
    \widehat{\mathbf A}_{r+1}
    = \mathbf X_{\sigma,r+1}
    - \sigma v_\theta(
        \mathbf X_{\sigma,r+1},\sigma;\mathbf o_{r+1}).
\end{equation}
After one standard $K$-NFE bootstrap, every later plan applies
\zcref{eq:one-step-update} with exactly one NFE.

Write the learned endpoint update as $F_{\sigma,\mathbf o}(\mathbf x)
\coloneqq\mathbf x-\sigma v_\theta(\mathbf x,\sigma;\mathbf o)$.
We characterize correction over the region traversed by the warm start. Assume
$F_{\sigma,\mathbf o}$ is locally $K_{\sigma,r+1}$-Lipschitz between the full
warm and reference intermediate states, the learned velocity has error at
most $\delta_{r+1}$ at the reference state, and the material acceleration of
the ideal path is bounded by $M_{r+1}$. Full statements are given in
\zcref{app:proofs}, together with the resulting finite-error bounds.

\paragraph{One-step endpoint stability.}
Let $c_{\sigma,r+1}\coloneqq\sigma\delta_{r+1}
+\tfrac{1}{2}M_{r+1}\sigma^2$ collect the local model and one-step integration
residuals. The corrected endpoint obeys
\begin{equation}
\label{eq:endpoint-bound}
    e_{r+1}
    \leq
    K_{\sigma,r+1}
    \big((1-\sigma)D_{r+1}+\eta_{\sigma,r+1}\big)
    +c_{\sigma,r+1}.
\end{equation}
The first term is the propagated initialization mismatch; the residual covers
model and one-step integration errors. $K_{\sigma,r+1}$ is the local corrective
gain along the neighborhood traversed by the warm start under the new observation,
rather than a global stability constant.

\paragraph{Sequential replanning stability.}
Combining temporal carry-over with the local correction gives
\begin{equation}
\label{eq:sequential-recursion}
    e_{r+1}\leq\alpha_r e_r+\beta_r.
\end{equation}
Here $\alpha_r\coloneqq(1-\sigma)K_{\sigma,r+1}\kappa_{H_r}$ and
$\beta_r\coloneqq K_{\sigma,r+1}((1-\sigma)\Delta_r(H_r)
+\eta_{\sigma,r+1})+c_{\sigma,r+1}$ summarize amplification and fresh
round-wise disturbance. If $\alpha_r\leq\bar\alpha<1$ and
$\beta_r\leq\bar\beta$ uniformly over rounds, then
\begin{equation}
\label{eq:asymptotic-bound}
    \limsup_{r\to\infty}e_r\leq\frac{\bar\beta}{1-\bar\alpha}.
\end{equation}
The full finite-round bound and a distributional corollary are deferred to
\zcref{app:proofs}.

These relations trace full-chunk prediction error and shifted-reference drift
through shared-noise attenuation and one frozen WAM correction. The asymptotic
bound is conditional: finite-sample diagnostics do not establish uniform
$\alpha_r<1$.

\subsection{Attention-Guided Lifetime of the Inherited Future}
\label{subsec:attention-replanning}

\begin{wrapfigure}[16]{r}{0.58\textwidth}
    \vspace{-0.45\baselineskip}
    \centering
    \includegraphics[width=\linewidth]{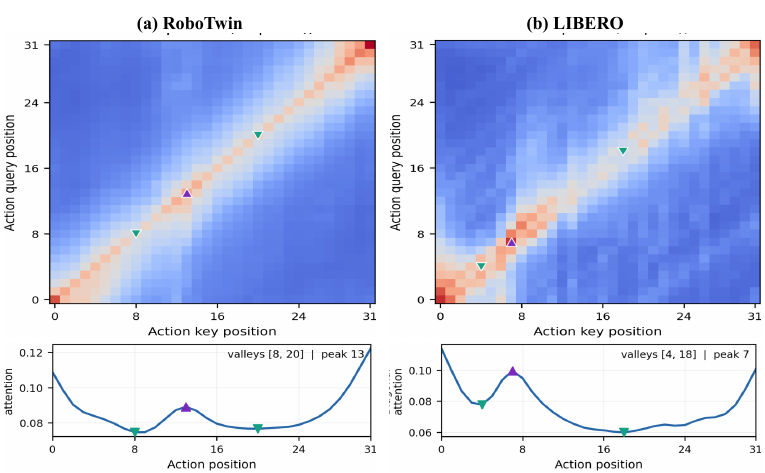}
    \standardfigurecaptiongap
    \footnotesize
    \caption{\raggedright Attention heatmaps and diagonals reveal two candidate
    handoff valleys on RoboTwin and LIBERO.}
    \label{fig:w-attention}
    \vspace{-0.25\baselineskip}
\end{wrapfigure}

A temporal prior is useful only while aligned with the unfolding task.
Replanning too early interrupts a coherent motion and shortens the reusable
future; replanning too late carries a stale prediction forward. InstantWAM thus
seeks a handoff where the current fragment is complete and the remaining suffix
still provides a useful start for one-step decoding.

The frozen WAM's action attention provides a model-native signal for this
handoff. It exposes the temporal dependencies formed during chunk generation:
strongly coupled tokens form coherent sub-motions, while weaker connections
indicate natural refresh points. The relevant boundary is therefore in the
organization of the predicted future, not only in adjacent-action geometry.

Across replans, the attention diagonal exhibits a stable W-shaped,
high--low--high--low--high profile. Its two valleys separate an interior
coupled fragment from the endpoint anchors. This non-monotonicity makes a
first-transition rule brittle: an AutoHorizon-style selector can stop at the
first trough around actions 11--12, or skip it and drift toward the maximum
horizon under another calibration \citep{wang2026vla_limits}. The interior rise
persists across RoboTwin profiles conditioned on $H\in\{12,18,24\}$, making its
neighboring valleys natural handoff candidates
\citep{du2022temporal,liu2023temporal_segment}.\looseness=-1

PACE-style action geometry \citep{nie2026pace} captures visible motion changes,
but a large change may still belong to one jointly generated sub-motion, while
a smooth trajectory may cross an internal temporal boundary. InstantWAM instead
selects the reuse horizon from the model that produced the inherited future.

\begin{samepage}
From row-normalized action attention $\mathbf M_r\in\mathbb R^{T\times T}$,
averaged over selected layers and heads, we smooth the main diagonal and select
the execution horizon through this restricted local-valley score:
\begin{equation}
\label{eq:dynamic-horizon}
d_{r,i}=M_{r,ii},\qquad
s_r(H)=\frac{1}{2\rho+1}\sum_{j=-\rho}^{\rho}d_{r,H-1+j},\qquad
H_r^\star=\arg\min_{H\in\mathcal H}s_r(H),
\end{equation}
using $\rho=2$. Rather than terminating at the first detected transition, we
compare the smoothed valley score inside a reuse-compatible candidate set
$\mathcal H$. The selected $H_r^\star$ lets the current coupled fragment finish
before the remaining actions are aligned, perturbed, and passed to the next
one-step decode. Experiments in \zcref{subsec:attention-results} compare this
criterion with fixed horizons, PACE-inspired replanning, and AutoHorizon.
\end{samepage}

\subsection{Complete Inference and Cost}
\label{subsec:algorithm}

\begin{wrapfigure}[15]{L}{0.56\textwidth}
\vspace{-0.55\baselineskip}
\refstepcounter{algorithm}
\label{alg:training-free-wam}
\hrule
\vspace{0.15\baselineskip}
\noindent\textbf{Algorithm \thealgorithm}\quad InstantWAM Inference
\vspace{0.15\baselineskip}
\hrule
\vspace{0.25\baselineskip}
\scriptsize
\begin{algorithmic}[1]
\REQUIRE Pretrained WAM $v_\theta$; chunk length $T$; bootstrap steps $K$;
noise timestep $\sigma$; candidate horizons $\mathcal H$; radius $\rho$
\STATE Observe $\mathbf o_0$; sample
$\boldsymbol\epsilon_0\sim\mathcal N(\mathbf0,\mathbf I)$
\STATE $(\widehat{\mathbf A}_0,\mathbf M_0)\gets
\operatorname{Solve}_{K}(v_\theta,\boldsymbol\epsilon_0;\mathbf o_0)$
\STATE $r\gets0$
\WHILE{the task is not terminated}
    \STATE Select $H_r^\star$ from the smoothed attention diagonal using
    \zcref{eq:dynamic-horizon}
    \STATE Execute $\widehat{\mathbf A}_r[0:H_r^\star]$; observe $\mathbf o_{r+1}$
    \IF{the task is terminated} \STATE \textbf{break} \ENDIF
    \STATE $\bar{\mathbf A}_{r+1}\gets\mathcal S_{H_r^\star}(\widehat{\mathbf A}_r)$;
    $\boldsymbol\epsilon_{r+1}\sim\mathcal N(\mathbf0,\mathbf I)$
    \STATE $\mathbf X_\sigma\gets(1-\sigma)\bar{\mathbf A}_{r+1}
    +\sigma\boldsymbol\epsilon_{r+1}$
    \STATE $(\mathbf u_{r+1},\mathbf M_{r+1})\gets
    \operatorname{WAM}_\theta(\mathbf X_\sigma,\sigma;\mathbf o_{r+1})$ \COMMENT{one NFE}
    \STATE $\widehat{\mathbf A}_{r+1}\gets\mathbf X_\sigma-\sigma\mathbf u_{r+1}$;
    $r\gets r+1$
\ENDWHILE
\ENSURE Executed robot trajectory
\end{algorithmic}
\vspace{0.15\baselineskip}
\hrule
\vspace{-0.35\baselineskip}
\end{wrapfigure}

\noindent An episode begins with one $K$-NFE bootstrap. Each later round selects
$H_r^\star$, executes that prefix, and carries the unused suffix into the next
round. The shifted suffix is perturbed at the re-entry timestep and corrected
once using \zcref{eq:one-step-update}; the complete procedure is summarized
step by step in \mbox{\zcref{alg:training-free-wam}}.

This yields an asymmetric decoding budget. If an episode contains $R$ planning
rounds, its amortized cost is $[K+(R-1)]/R=1+(K-1)/R$ NFEs, approaching one as
$R$ grows. Only the initial round performs multi-step integration; every later
round performs exactly one frozen WAM evaluation. Operationally, the cross-round
state consists only of the previous action chunk
and its native attention map. The frozen decoder receives a shifted, perturbed
suffix, while attention selects $H$ without an extra NFE. Each update therefore
uses one suffix alignment, one Gaussian interpolation, one WAM evaluation, and
one attention-diagonal reduction. The acceleration comes from reorganizing the
generation process itself: generate the future once, then keep it in motion.

\suppressfloats[t]
\section{Experiments}
\label{sec:experiments}

Our experiments ask three questions: (i) can a temporal prior turn multi-step
WAM inference into a training-free one-step correction; (ii) does the gain
indeed come from starting closer and locally correcting the inherited plan,
as measured in \zcref{fig:teacher-alignment,fig:teacher-diagnostics}; and
(iii) can action attention decide when the inherited future should be
replanned without adding a learned horizon controller?\looseness=-1

\subsection{Experimental Setup}
\label{subsec:exp-setup}

We evaluate FastWAM without retraining on RoboTwin~2.0 \citep{chen2025robotwin}
and LIBERO \citep{liu2023libero}: the first chunk uses its 10-NFE solver and every
later chunk uses Algorithm~1. Fixed horizons are $H=24$ and $H=10$; complete
evaluation and ablation protocols are in
\zcref{app:experimental-protocol}.\looseness=-1

\subsection{Training-Free One-Step Inference}
\label{subsec:main-results}

\begin{table*}[!ht]
\centering
\scriptsize
\begin{minipage}[t]{0.49\textwidth}
\centering
\setlength{\tabcolsep}{1.5pt}
\textbf{(a) RoboTwin~2.0}\\[2pt]
\scalebox{0.88}{%
\begin{tabular*}{1.12\linewidth}{@{\extracolsep{\fill}}lcccc@{}}
\toprule
Method & Emb. PT & Clean & Rand. & Avg.\\
\midrule
OpenVLA & -- & -- & -- & --\\
$\pi_0$ & \checkmark & 65.92\relloss{$-25.96$} & 58.40\relloss{$-33.38$} & 62.2\relloss{$-29.6$}\\
$\pi_{0.5}$ & \checkmark & 82.74\relloss{$-9.14$} & 76.76\relloss{$-15.02$} & 79.8\relloss{$-12.0$}\\
LingBot-VA & \checkmark & 92.90\relgain{$+1.02$} & 91.50\relloss{$-0.28$} & \textbf{92.2\relgain{$+0.4$}}\\
Motus & \checkmark & 88.66\relloss{$-3.22$} & 87.02\relloss{$-4.76$} & 87.8\relloss{$-4.0$}\\
FastWAM (10 NFE) & -- & 91.88 & 91.78 & 91.83\\
\midrule
Ours, fixed & -- & 91.20\relloss{$-0.68$} & 89.60\relloss{$-2.18$} & 90.40\relloss{$-1.43$}\\
\textbf{Ours, attention} & -- & 91.48\relloss{$-0.40$} & 91.06\relloss{$-0.72$} & \textbf{91.27\relloss{$-0.56$}}\\
\bottomrule
\end{tabular*}
}
\end{minipage}
\hfill
\begin{minipage}[t]{0.49\textwidth}
\centering
\setlength{\tabcolsep}{1.0pt}
\textbf{(b) LIBERO}\\[2pt]
\scalebox{0.88}{%
\begin{tabular*}{1.12\linewidth}{@{\extracolsep{\fill}}lccccc@{}}
\toprule
Method & Spatial & Object & Goal & Long & Avg.\\
\midrule
OpenVLA & 84.7\relloss{$-13.5$} & 88.4\relloss{$-11.6$} & 79.2\relloss{$-17.8$} & 53.7\relloss{$-41.5$} & 76.5\relloss{$-21.1$}\\
$\pi_0$ & 96.8\relloss{$-1.4$} & 98.8\relloss{$-1.2$} & 95.8\relloss{$-1.2$} & 85.2\relloss{$-10.0$} & 94.1\relloss{$-3.5$}\\
$\pi_{0.5}$ & 98.8\relgain{$+0.6$} & 98.2\relloss{$-1.8$} & 98.0\relgain{$+1.0$} & 92.4\relloss{$-2.8$} & 96.9\relloss{$-0.7$}\\
LingBot-VA & 98.5\relgain{$+0.3$} & 99.6\relloss{$-0.4$} & 97.2\relgain{$+0.2$} & 98.5\relgain{$+3.3$} & \textbf{98.5\relgain{$+0.9$}}\\
Motus & 96.8\relloss{$-1.4$} & 99.8\relloss{$-0.2$} & 96.6\relloss{$-0.4$} & 97.6\relgain{$+2.4$} & 97.7\relgain{$+0.1$}\\
FastWAM (10 NFE) & 98.2 & 100.0 & 97.0 & 95.2 & 97.6\\
\midrule
Ours, fixed & 96.2\relloss{$-2.0$} & 99.0\relloss{$-1.0$} & 95.6\relloss{$-1.4$} & 92.4\relloss{$-2.8$} & 95.80\relloss{$-1.80$}\\
\textbf{Ours, attention} & 96.0\relloss{$-2.2$} & 99.0\relloss{$-1.0$} & 95.2\relloss{$-1.8$} & 92.8\relloss{$-2.4$} & \textbf{95.75\relloss{$-1.85$}}\\
\bottomrule
\end{tabular*}
}
\end{minipage}
\caption{Overall success on RoboTwin 2.0 and LIBERO. Published baselines are
from FastWAM; signed values are percentage-point changes from FastWAM. See
\zcref{app:table-configurations} for setup.}
\label{tab:main-results}
\end{table*}

InstantWAM reaches 91.27\% on RoboTwin, within 0.56 points of 10-NFE FastWAM; on saturated LIBERO,
it reaches 95.75\% versus 97.60\%.\looseness=-1

\subsection{\texorpdfstring{\textcolor{black}{Generalization across Models and Environments}}{Generalization across Models and Environments}}
\label{subsec:generalization}

\rebuttaladd{We apply the same inference principle to two additional frozen
models: FasterWAM, with a DoT architecture and a single-layer action expert,
and $\pi_{0.5}$. All variants operate without additional training. We evaluate
cross-model transfer on RoboTwin-15 and LIBERO, and further test environment
variation on a 168-variant LIBERO-Plus subset. Each comparison uses the same
model's standard inference as its reference.}

\begin{table}[H]
\centering
\normalcolor
\scriptsize
\setlength{\tabcolsep}{2pt}
\begin{minipage}[t]{0.49\textwidth}
\centering
\textbf{(a) FasterWAM}\\[3pt]
\begin{tabular*}{\linewidth}{@{\extracolsep{\fill}}lrrr@{}}
\toprule
\multicolumn{4}{c}{RoboTwin-15}\\
Variant & Clean & Rand. & Avg.\\
\midrule
Standard & 88.33 & 83.67 & 86.00\\
Ours, fixed & 85.33 & 81.33 & 83.33\\
Ours, attention & 85.00 & 86.33 & 85.67\\
\bottomrule
\end{tabular*}\\[5pt]
\begin{tabular*}{\linewidth}{@{\extracolsep{\fill}}lrrrrr@{}}
\toprule
\multicolumn{6}{c}{LIBERO-Plus (168 variants)}\\
Variant & Spat. & Obj. & Goal & Long & Avg.\\
\midrule
Standard & 71.43 & 85.71 & 69.05 & 78.57 & 76.19\\
Ours, attention & 64.29 & 88.10 & 73.81 & 76.19 & 75.60\\
\bottomrule
\end{tabular*}
\end{minipage}\hfill
\begin{minipage}[t]{0.49\textwidth}
\centering
\textbf{(b) $\pi_{0.5}$}\\[3pt]
\begin{tabular*}{\linewidth}{@{\extracolsep{\fill}}lrrr@{}}
\toprule
\multicolumn{4}{c}{RoboTwin-15}\\
Variant & Clean & Rand. & Avg.\\
\midrule
Standard & 22.67 & 14.67 & 18.67\\
Ours, fixed & 20.33 & 19.33 & 19.83\\
Ours, attention & 22.67 & 22.67 & 22.67\\
\bottomrule
\end{tabular*}\\[5pt]
\begin{tabular*}{\linewidth}{@{\extracolsep{\fill}}lrrrrr@{}}
\toprule
\multicolumn{6}{c}{LIBERO}\\
Variant & Spat. & Obj. & Goal & Long & Avg.\\
\midrule
Standard & 95.80 & 95.60 & 89.40 & 77.80 & 89.65\\
Ours, fixed & 99.00 & 97.40 & 97.00 & 90.80 & 96.05\\
\bottomrule
\end{tabular*}
\end{minipage}
\caption{\rebuttaladd{Success rates (\%) across models and environments,
grouped by model. Fixed variants use temporal reuse without attention-based
horizon selection. Standard inference is evaluated with the same model and
benchmark configuration. See App.~\ref{app:generalization-protocol} for
inference budgets, complete evaluation protocols, sample counts, and
model-specific inference settings.}}
\label{tab:generalization}
\end{table}

\rebuttaladd{On FasterWAM, attention-guided updates retain 85.67\%
RoboTwin-15 success versus 86.00\% with standard inference, while randomized
success increases from 83.67\% to 86.33\%. On $\pi_{0.5}$, success increases
from 18.67\% to 22.67\% on RoboTwin-15 and from 89.65\% to 96.05\% on LIBERO;
LIBERO-Long improves by 13.00 percentage points. Fixed-horizon
updates achieve 83.33\% on FasterWAM and 19.83\% on $\pi_{0.5}$ on
RoboTwin-15; attention increases these to 85.67\% and 22.67\%, respectively.
On the LIBERO-Plus subset, attention-guided updates achieve
75.60\% versus 76.19\% for standard inference. Together, these results extend temporal reuse and local
flow correction across different action architectures and evaluation
environments. The $\pi_{0.5}$ RoboTwin comparisons are independently sampled;
its LIBERO re-entry parameter is selected on 80 combinations included in the
full evaluation, with 96.30\% success on the remaining 1,920 episodes.
App.~\ref{app:generalization-protocol} details these evaluation protocols.
The fixed variants isolate temporal reuse and correction, while the attention
variants test the additional effect of adapting feedback timing to each plan.
Across both backbones, the inherited plan links successive predictions, and
each frozen model corrects that plan through its own observation-conditioned
action dynamics.}

\subsection{Reuse the Future, but Re-enter the Flow}
\label{subsec:ablation}

\rebuttaladd{To test the center-matching prediction in
\zcref{subsec:start-closer}, we vary plan scaling and noise injection
independently in a separate RoboTwin-15 ablation (600 episodes per variant,
$H=24$, one evaluation per update; Tables~\ref{tab:reentry-moments}
and~\ref{tab:reentry-success}). Scaling alone raises success from 45.67\% to
80.33\%, close to the 82.50\% of full re-entry. With RTI-DP-style direct
initialization, the best of the four refinement budgets tested reaches only
51.17\% ($K=3$, Table~\ref{tab:fastwam-baselines}). These results identify
the mismatch between the input center and the re-entry timestep as the main
source of the gap on RoboTwin-15.}

\begin{table}[H]
\centering
\small
\setlength{\tabcolsep}{7pt}
\resizebox{\textwidth}{!}{%
\begin{tabular}{llccccccc}
\toprule
Method & Removed & \rebuttaladd{NFE} & RoboTwin2.0-15 & Spatial & Object & Goal & Long & Avg.\\
\midrule
FastWAM (10 NFE) & -- & \rebuttaladd{$10\to10$} & 84.80 & 98.20 & 100.00 & 97.00 & 95.20 & 97.60\\
Fresh Noise & temporal reuse & \rebuttaladd{$1\to1$} & 57.83\relloss{$-26.97$} & 96.60\relloss{$-1.60$} & 98.80\relloss{$-1.20$} & 94.60\relloss{$-2.40$} & 91.40\relloss{$-3.80$} & 95.35\relloss{$-2.25$}\\
\rebuttaladd{Fresh Noise} & \rebuttaladd{temporal reuse} & \rebuttaladd{$10\to1$} & \rebuttaladd{55.50} & \rebuttaladd{97.00} & \rebuttaladd{99.60} & \rebuttaladd{95.20} & \rebuttaladd{92.40} & \rebuttaladd{96.05}\\
Direct Prior & flow re-entry & \rebuttaladd{$10\to1$} & 44.50\relloss{$-40.30$} & 95.60\relloss{$-2.60$} & 98.20\relloss{$-1.80$} & 94.20\relloss{$-2.80$} & 92.80\relloss{$-2.40$} & 95.20\relloss{$-2.40$}\\
\textbf{Ours, fixed} & none & \rebuttaladd{$10\to1$} & \textbf{81.50\relloss{$-3.30$}} & 96.20\relloss{$-2.00$} & \textbf{99.00\relloss{$-1.00$}} & \textbf{95.60\relloss{$-1.40$}} & 92.40\relloss{$-2.80$} & \textbf{95.80\relloss{$-1.80$}}\\
\bottomrule
\end{tabular}
}
\caption{Structural ablations. Signed values are percentage-point changes from
FastWAM where shown. \rebuttaladd{NFE denotes first-plan $\to$ subsequent-plan
calls. The added Fresh Noise $10\to1$ row matches the initial and subsequent
budgets of Ours, fixed.} See
\zcref{app:table-configurations} for setup.}
\label{tab:prior-ablation}
\end{table}
\vspace{-1.0\baselineskip}

\noindent
\begin{minipage}[t]{0.40\textwidth}
    \vspace{0pt}
    \centering
    \includegraphics[width=\linewidth]{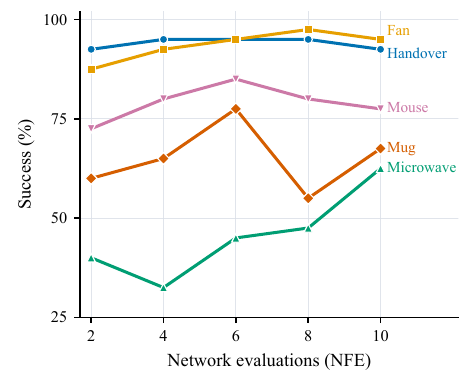}
    \manualfigurecaptiongap
    \refstepcounter{figure}\label{fig:taskwise-nfe-sweep}
    \parbox{0.92\linewidth}{\footnotesize\raggedright
    Figure~\thefigure: RoboTwin success versus NFE; the best budget is
    task-dependent.}
\end{minipage}\hfill
\begin{minipage}[t]{0.56\textwidth}
    \vspace{0pt}
    \rebuttaladd{With identical $10\to1$ budgets, Ours, fixed achieves
    81.50\% on RoboTwin-15 versus 55.50\% for Fresh Noise, a 26.00-point
    advantage. Direct Prior achieves 44.50\% despite also receiving the latest
    observation. The original $1\to1$ Fresh Noise control reaches
    57.83\%. On LIBERO, budget-matched Fresh Noise and Ours, fixed achieve
    96.05\% and 95.80\%, respectively. The RoboTwin benefit therefore persists
    after controlling the first-plan generation budget.
    \zcref{fig:taskwise-nfe-sweep} provides a complementary view: the best
    budget varies by task, while temporal reuse enables one-step updates
    without fresh noise initialization.}
\end{minipage}

\vspace{-0.20\baselineskip}
\noindent
\begin{minipage}[t]{0.58\textwidth}
    \vspace{0pt}
    \textbf{Closer source.}
    Matched-reference analysis compares full-chunk intermediate states over
    $1{,}374$ warm replans. Median discrepancy to the teacher state is $0.0893$
    for the shifted warm state, versus $0.2233$ for the unshifted state and
    $0.8474$ for Gaussian noise (\zcref{fig:teacher-alignment}).

    The unshifted and noise medians are therefore $2.50\times$ and $9.49\times$
    larger. The shifted state is closer on $76.1\%$ of shifted--unshifted pairs
    and every shifted--noise pair. This isolates the benefit of temporal
    alignment before endpoint correction. Some replans already have a small
    unshifted discrepancy, while alignment removes the large stale-state tail.
    Thus, the shifted state provides a closer starting point across the replan
    population, rather than improving only a few outliers in the evaluation set.
\end{minipage}\hfill
\begin{minipage}[t]{0.38\textwidth}
    \vspace{0pt}
    \centering
    \scalebox{1}[1.10]{\includegraphics[width=\linewidth]{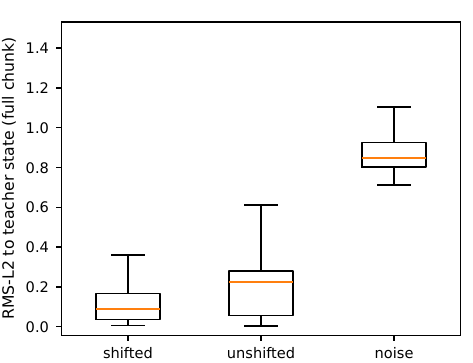}}
    \manualfigurecaptiongap
    \refstepcounter{figure}\label{fig:teacher-alignment}
    \parbox{0.92\linewidth}{\footnotesize\raggedright
    Figure~\thefigure: Intermediate-state alignment to the teacher
    trajectory.}
\end{minipage}

\begin{figure}[H]
\noindent
\begin{minipage}[b]{0.64\textwidth}
\centering
\begin{minipage}[t]{0.485\linewidth}
    \centering
    \raisebox{8pt}{\includegraphics[width=\linewidth]{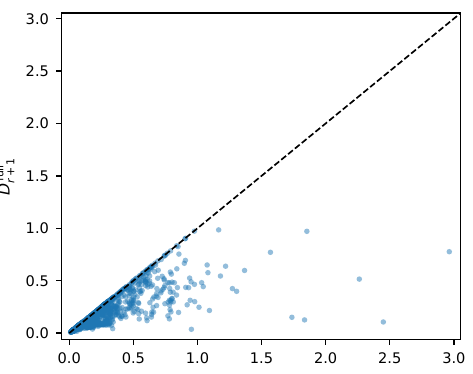}}
\end{minipage}\hfill
\begin{minipage}[t]{0.485\linewidth}
    \centering
    \raisebox{8pt}{\includegraphics[width=\linewidth]{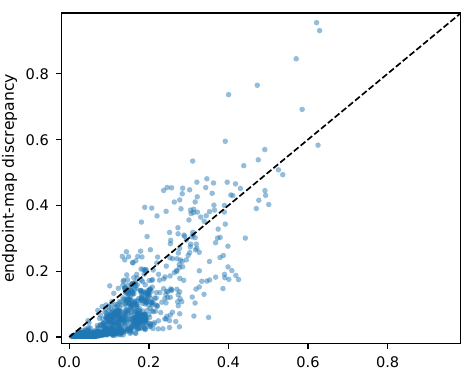}}
\end{minipage}
\par\vspace{4pt}
\standardfigurecaptiongap
\footnotesize
\caption{\raggedright Matched-reference diagnostics. \textbf{(a)} All $1{,}374$ replans
satisfy $D_{r+1}\leq B_{r+1}^{\mathrm{prior}}$; the median ratio is $0.892$.
\textbf{(b)} Endpoint discrepancy decreases along $92.4\%$ of observed
directions; median sampled directional gain $\widehat K_r$ is $0.236$.}
\label{fig:teacher-diagnostics}
\end{minipage}\hfill
\raisebox{4pt}{%
\begin{minipage}[b]{0.33\textwidth}
\textbf{Local correction.}
At the deployed timestep, endpoint discrepancy decreases along $92.4\%$ of
observed directions (\zcref{fig:teacher-diagnostics}(b)); the median sampled
directional gain is $\widehat K_r=0.236$. Definitions and quantiles are given in
\zcref{tab:theory-diagnostics}.

\rebuttaladd{Direct replay reduces macro-average error by 66.9\% under
teacher-plan inheritance and 66.5\% under continuous self-inheritance,
confirming effective correction without intermediate teacher resets.}
\end{minipage}}
\end{figure}

\noindent\textbf{Complete-chunk carry-over.}
Let $B_{r+1}^{\mathrm{prior}}=\|\mathcal S_H(\widehat{\mathbf A}_r-
\mathbf A_r^\star)\|_{\mathrm{RMS}}+\Delta_r(H)$. All $1{,}374$ points satisfy
$D_{r+1}\leq B_{r+1}^{\mathrm{prior}}$, with median ratio $0.892$
(\zcref{fig:teacher-diagnostics}(a)). This is the direct data-dependent
triangle bound underlying the looser operator bound in \zcref{eq:overlap-bound}.

The scatter uses complete chunks, so inherited, padded, and shifted-reference
components all enter before endpoint correction is evaluated.

\rebuttaladd{\noindent\textbf{Directly measuring the correction.}
We replayed 1,691 replans offline from 150 frozen-teacher episodes on
RoboTwin-15. With equal weight per task, one correction reduced full-chunk
RMS error to the teacher endpoint from 0.22110 to 0.07321 (66.9\%) when
reusing the teacher's previous plan and from 0.28806 to 0.09648 (66.5\%)
when reusing the model's own plans without resets. In the latter case, the
task-averaged fraction of replans with lower error was 99.64\%
(App.~\ref{app:frozen-teacher-replay}, \zcref{fig:replay-correction,fig:replay-continuous}).}

\clearpage

\subsection{Closed-Loop Error Propagation}
\label{subsec:error-propagation}

\begin{figure}[H]
\sbox{\errorpanelbox}{%
\begin{minipage}[t]{0.38\textwidth}
    \vspace{0pt}
    \centering
    \includegraphics[width=\linewidth]{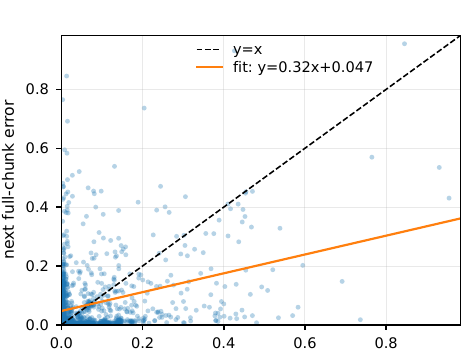}
    \standardfigurecaptiongap
    \caption{Round-to-round full-chunk prediction error across all successive warm-start replans.}
    \label{fig:error-propagation-main}
\end{minipage}}
\setlength{\errorpanelheight}{\dimexpr\ht\errorpanelbox+\dp\errorpanelbox\relax}
\noindent\usebox{\errorpanelbox}\hfill
\begin{minipage}[t][\errorpanelheight][s]{0.58\textwidth}
\vspace{0pt}
\fontsize{10}{12.8}\selectfont
\rebuttaladd{\textbf{Round-to-round error.}
Warm starts feed each corrected plan into the next. On the original
fixed-$H=18$ teacher-reference subset, 1,284 successive warm-to-warm pairs
follow $e_{r+1}=0.320e_r+0.0471$
(\zcref{fig:error-propagation-main}). The sub-unit slope summarizes a
non-explosive average trend over the observed range.}
\par\vfill
\rebuttaladd{The positive intercept and $R^2=0.105$ reflect fresh round-level disturbance
and substantial trajectory heterogeneity. Most pairs lie in the low-error
region, while sparse high-error transitions contribute much of the dispersion.
These closed-loop measurements complement the separate 150-episode offline replay.}
\end{minipage}
\end{figure}

\begin{figure}[H]
\sbox{\errorpanelbox}{%
\begin{minipage}[t]{0.46\textwidth}
    \vspace{0pt}
    \centering
    \includegraphics[width=\linewidth]{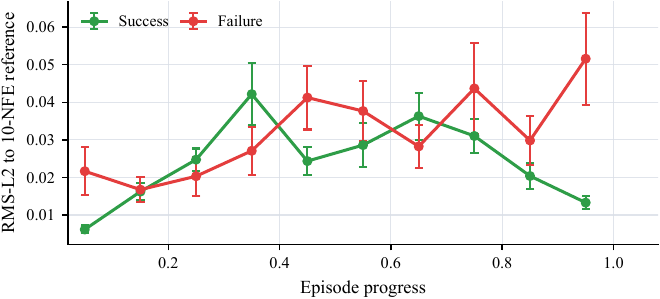}
    \standardfigurecaptiongap
    \caption{Episode-progress error (mean $\pm$ standard error).
Successful trajectories remain stable, whereas failures grow increasingly
variable after mid-episode and diverge near task completion.}
    \label{fig:error-progress-main}
\end{minipage}}
\setlength{\errorpanelheight}{\dimexpr\ht\errorpanelbox+\dp\errorpanelbox\relax}
\noindent\usebox{\errorpanelbox}\hfill
\begin{minipage}[t][\errorpanelheight][s]{0.50\textwidth}
\vspace{0pt}
\fontsize{10}{13.1}\selectfont
\rebuttaladd{\textbf{Where reuse becomes difficult.}
Binning the same rollout trajectories by progress reveals a stage-dependent
pattern (\zcref{fig:error-progress-main}). Successful episodes show no
late-stage rise and finish at their lowest post-bootstrap error; failed
episodes become less accurate and more variable after mid-episode, with
larger deviations near completion.}
\par\vfill
\rebuttaladd{This pattern motivates an online consistency check that can selectively
refresh the inherited plan through full decoding while preserving temporal
reuse during the rest of execution.}
\end{minipage}
\end{figure}

\subsection{Attention-Guided Replanning}
\label{subsec:attention-results}

For a length-$T$ chunk, replanning after $H$ actions leaves $T-H$ genuinely
predicted actions in the aligned suffix; the remaining $H$ positions require
padding. Replanning moderately before the nominal FastWAM boundary therefore
offers a longer informative prior. Replanning too early, however, can interrupt
a coherent motion and increases policy calls. We use action attention to
resolve this trade-off inside the restricted search window.

Across RoboTwin, attention-guided replanning improves success from 90.40\% to
91.27\% while reducing the average horizon from 24 to 18.21; the gain holds in
clean (91.48\%) and randomized (91.06\%) conditions. On LIBERO, it selects
$H\in[8,10]$ (mean 9.67) while matching saturated fixed-horizon performance
(95.75\% versus 95.80\%).

\clearpage
\begin{wraptable}[11]{r}{0.58\textwidth}
\vspace{-0.35\baselineskip}
\scriptsize
\setlength{\tabcolsep}{2.4pt}
\renewcommand{\arraystretch}{0.88}
\begin{tabular*}{\linewidth}{@{\extracolsep{\fill}}llccc@{}}
\toprule
Dataset & Replanning & Avg. $H$ & Episodes & Success\\
\midrule
RoboTwin2.0-Full & Fixed $H=24$ & 24 & 10,000 & 90.40\\
RoboTwin2.0-Full & Attention, 12--24 & 18.21\relgain{$-5.79$} & 10,000 & \textbf{91.27\relgain{$+0.87$}}\\
\midrule
RoboTwin2.0-15 & Fixed $H=24$ & 24 & 3,000 & 82.93\\
RoboTwin2.0-15 & Fixed $H=18$ & 18\relgain{$-6.00$} & 3,000 & 84.57\relgain{$+1.64$}\\
RoboTwin2.0-15 & Fixed $H=12$ & 12\relgain{$-12.00$} & 3,000 & 83.73\relgain{$+0.80$}\\
RoboTwin2.0-15 & Attention, 12--24 & 18.38\relgain{$-5.62$} & 3,000 & \textbf{84.83\relgain{$+1.90$}}\\
\midrule
LIBERO-40 & Fixed $H=10$ & 10 & 2,000 & \textbf{95.80}\\
LIBERO-40 & Attention, 8--10 & 9.67\relgain{$-0.33$} & 2,000 & 95.75\relloss{$-0.05$}\\
\bottomrule
\end{tabular*}
\vspace{-0.35\baselineskip}
\caption{\raggedright Fixed versus attention-guided replanning. Deltas are
relative to the first row in each block. Blue marks gains, including lower $H$.
See \zcref{app:table-configurations} for setup.}
\label{tab:attention-results}
\vspace{-0.35\baselineskip}
\end{wraptable}

On the same 15-task subset, fixed $H=12$, $H=18$, and $H=24$ reach 83.73\%,
84.57\%, and 82.93\%; attention reaches 84.83\%. The matched-control analysis
is separate: among
$2{,}738$ shared accepted-seed episodes, attention exceeds fixed $H=18$ by 0.88
points (task-cluster bootstrap 95\% CI $[-1.41,2.40]$). Thus attention matches
$H=18$ while choosing $H$ online; see \zcref{app:attention-visualizations} for
cross-task stability.

With the same frozen checkpoint and $10\!\rightarrow\!1$ warm-start schedule,
attention leads tuned AutoHorizon by 2.50 percentage points
(\zcref{tab:dynamic-replanning}). Official AutoHorizon \citep{wang2026vla_limits}
selects the maximum $H=32$ in 99.34\% of replans. We match evaluation scale
without assuming seed pairing.

\begin{table}[H]
\centering
\scriptsize
\setlength{\tabcolsep}{3.2pt}
\begin{tabular*}{0.98\columnwidth}{@{\extracolsep{\fill}}lccccc@{}}
\toprule
Replanning rule & Clean & Rand. & Avg. $H$ & NFE/step & Success\\
\midrule
PACE-inspired & 83.33 & 81.67 & 19.73 & 0.0808 & 82.50\\
AutoHorizon (official) & 75.00\relloss{$-8.33$} & 73.00\relloss{$-8.67$} & 31.85\relloss{$+12.12$} & 0.0581\relgain{$-0.0227$} & 74.00\relloss{$-8.50$}\\
AutoHorizon-tuned & 85.00\relgain{$+1.67$} & 82.67\relgain{$+1.00$} & 17.36\relgain{$-2.37$} & 0.0893\relloss{$+0.0085$} & 83.83\relgain{$+1.33$}\\
\textbf{Ours, attention} & \textbf{87.67\relgain{$+4.34$}} & \textbf{85.00\relgain{$+3.33$}} & 18.32\relgain{$-1.41$} & 0.0873\relloss{$+0.0065$} & \textbf{86.33\relgain{$+3.83$}}\\
\bottomrule
\end{tabular*}
\caption{Comparison of dynamic replanning rules on the fixed 15-task RoboTwin
subset. AutoHorizon includes both released and task-adapted tuned variants. See
\zcref{app:table-configurations} for setup.}
\label{tab:dynamic-replanning}
\end{table}
\vspace{-2.0\baselineskip}

\pagebreak[3]
\subsection{Inference Efficiency}
\label{subsec:efficiency}

\begin{table}[H]
\vspace{-0.35\baselineskip}
\begin{minipage}[t]{0.38\textwidth}
\vspace{0pt}
FastWAM uses 10 evaluations per replan; ours uses 10 at bootstrap and one
thereafter (1.62 NFEs on average; 83.8\% fewer). \zcref{tab:latency-main}
reports call latency of $590.6\!\to\!185.2$ ms ($3.19\times$), episode planning
of $6.814\!\to\!2.755$ s ($2.47\times$), and per-step latency of
$25.676\!\to\!10.571$ ms ($2.43\times$).
\end{minipage}\hfill
\begin{minipage}[t]{0.59\textwidth}
\vspace{0pt}
\centering
\scriptsize
\setlength{\tabcolsep}{2.8pt}
\begin{tabular*}{\linewidth}{@{\extracolsep{\fill}}lccc@{}}
\toprule
Method & Call (ms) & Plan (s/ep) & Plan (ms/step)\\
\midrule
FastWAM native & 590.6 & 6.814 & 25.676\\
Ours, fixed $H=24$ & 176.5\relgain{$-414.1$} & \textbf{2.195\relgain{$-4.619$}} & \textbf{7.680\relgain{$-17.996$}}\\
Ours, fixed $H=18$ & \textbf{169.6\relgain{$-421.0$}} & 2.620\relgain{$-4.194$} & 9.677\relgain{$-15.999$}\\
Ours, attention & 185.2\relgain{$-405.4$} & 2.755\relgain{$-4.059$} & 10.571\relgain{$-15.105$}\\
\bottomrule
\end{tabular*}
\vspace{-0.25\baselineskip}
\caption{\raggedright End-to-end planning latency. Signed values are reductions
from FastWAM; call latency amortizes the 10-NFE bootstrap. Metrics
include replan frequency.}
\label{tab:latency-main}
\end{minipage}
\vspace{-0.55\baselineskip}
\end{table}

\section{Conclusion and Limitations}
\label{sec:conclusion}

Robot motion does not restart when a policy replans; action generation need not
either. We reuse the unexecuted future as a generative state: align it, re-enter
the frozen flow, correct once, and let attention set its trust horizon. This
turns cross-round overlap into computation while retaining near-multi-step
performance at 1.62 average NFEs. Unlike independent-sample warm starts
\citep{scholz2025warm} and horizon selectors
\citep{zhao2026dehp,wang2026vla_limits}, ours reuses computation across rounds.
\rebuttaladd{Experiments on FasterWAM and $\pi_{0.5}$ extend this inference
principle across model architectures: one-step updates retain near-standard
performance on FasterWAM and improve $\pi_{0.5}$ success on RoboTwin-15 and
LIBERO.}

\rebuttaladd{We evaluated cross-round error propagation in closed-loop rollouts
and paired replay. Across 90 fixed-horizon closed-loop episodes, a linear fit of
successive full-chunk errors over 1,284 adjacent replan pairs yielded a slope of
0.320 (\zcref{fig:error-propagation-main}). In a separate offline replay, we
evaluated 1,691 replan points from 150 reference trajectories. With equal weight
per task, the inherited error was attenuated after one update in 91.34\% of valid
measured directions (App.~\ref{app:frozen-teacher-replay}).}

\rebuttaladd{Equation~\eqref{eq:sequential-recursion} characterizes finite-round
error propagation under the local assumptions in Sec.~\ref{subsec:one-step}.
The asymptotic bound in Eq.~\eqref{eq:asymptotic-bound} further assumes uniform
contraction and a uniform bound on the error introduced at each replan. For
InstantWAM, uniform contraction serves as a theoretical assumption in this
asymptotic analysis. Its validity throughout replanning remains to be
characterized theoretically, and the inference procedure leaves it unenforced.}

\rebuttaladd{Future work will combine online observation-conditioned consistency
checks with selective fallback to full decoding when the inherited plan becomes
unreliable. Real-robot validation will test temporal reuse under physical
execution error, observation noise, latency, and unmodeled disturbances.}

\flushbottom
\subsection*{AI Use Statement}
Generative AI tools were used for language editing, literature organization,
and assistance with analysis and typesetting code. The author manually checked
the cited papers, quantitative claims, mathematical content, and compiled
artifact, and takes responsibility for the complete paper.

\subsection*{Reproducibility Statement}
The main text specifies the inference equations, evaluation protocol, and all
reported hyperparameters, including the complete inference algorithm. The
appendix provides detailed evaluation protocols, derivations, per-task results,
sensitivity analyses, and attention diagnostics; the
supplementary material provides the core inference implementation.\looseness=-1

\bibliography{references}
\bibliographystyle{iclr2027_conference}
\clearpage

\appendix
\section*{Appendix}

\section{Derivation of the Error Chain}
\label{app:proofs}

We analyze fidelity to the standard full-flow WAM on the complete action chunk.
All norms are taken in normalized action space and conditioned on the
observation. For a random (or deterministic) matrix
$Z\in\mathbb R^{m\times d_a}$, define
\begin{equation}
    \|Z\|_{\mathrm{RMS},m}
    \coloneqq\left(\mathbb E\frac{\|Z\|_F^2}{m d_a}\right)^{1/2}.
\end{equation}
For deterministic $Z$, the expectation is omitted equivalently. The main proof
always uses $m=T$ and suppresses this subscript. Shorter-block norms appear only
in the optional overlap--padding decomposition below. The expectation may
subsequently include observations, and no independence between consecutive
plans or injected noise is required.

\subsection{Assumptions and Notation}

The three round-wise quantities in the main text are defined on all $T$ actions:
\begin{align}
e_r&\coloneqq\left\|\widehat{\mathbf A}_r-
\mathbf A_r^\star\right\|_{\mathrm{RMS}},\\
\Delta_r(H_r)&\coloneqq\left\|\mathcal S_{H_r}(\mathbf A_r^\star)-
\mathbf A_{r+1}^\star\right\|_{\mathrm{RMS}},\\
D_{r+1}&\coloneqq\left\|\mathcal S_{H_r}(\widehat{\mathbf A}_r)-
\mathbf A_{r+1}^\star\right\|_{\mathrm{RMS}}.
\label{eq:roundwise-errors}
\end{align}
The derivation uses the following local sufficient conditions.
\begin{enumerate}[leftmargin=2em,itemsep=2pt,topsep=2pt]
    \item \textbf{Shared randomness.} The warm interpolant and linear reference
    use the same realization $\boldsymbol\epsilon_r$ over the complete chunk.

    \item \textbf{Complete-chunk update regularity.} On the segment joining
    $\mathbf X_{\sigma,r}^\star$ and $\mathbf X_{\sigma,r}$ in
    $\mathbb R^{T\times d_a}$, the endpoint map $F_{\sigma,\mathbf o_r}$ is
    $K_{\sigma,r}$-Lipschitz. Thus all cross-token effects, including those from
    padded inputs through bidirectional attention, are included in one map.
    If $v_\theta$ is locally $L_{\theta,r}$-Lipschitz, then
    $K_{\sigma,r}\leq1+\sigma L_{\theta,r}$.

    \item \textbf{Bounded local model and integration errors.} At the reference
    intermediate state, $\|v_\theta-v^\star\|_{\mathrm{RMS}}\leq\delta_r$.
    Along the ideal remaining path,
    $\|\mathcal D_t v^\star\|_{\mathrm{RMS}}\leq M_r$.

    \item \textbf{Finite second moments.} Reference chunks, predictions, noise,
    and velocity evaluations have finite second moments.
\end{enumerate}
These assumptions are local to the states and observations under analysis;
consecutive reference chunks may differ.

\subsection{Complete-Chunk Temporal-Prior Propagation}

\paragraph{Shift-and-pad operator.}
Fix $r$, write $H=H_r$, and let
$Z=(z_0,\ldots,z_{T-1})$. By construction,
\begin{equation}
\|\mathcal S_H(Z)\|_F^2
=\sum_{i=H}^{T-2}\|z_i\|_2^2+(H+1)\|z_{T-1}\|_2^2
\leq(H+1)\|Z\|_F^2.
\end{equation}
The input and output have the same $T d_a$ normalization, hence
\begin{equation}
\|\mathcal S_H(Z)\|_{\mathrm{RMS}}
\leq\kappa_H\|Z\|_{\mathrm{RMS}},
\qquad
\kappa_H\coloneqq\|\mathcal S_H\|_{\mathrm{op}}=\sqrt{H+1}.
\end{equation}
Equality is attained when only the final input action is nonzero.

\paragraph{Propagation bound.}
Linearity gives the complete-chunk decomposition
\begin{align}
&\mathcal S_H(\widehat{\mathbf A}_r)-\mathbf A_{r+1}^\star\nonumber\\
&\quad=\mathcal S_H(\widehat{\mathbf A}_r-\mathbf A_r^\star)
+\big(\mathcal S_H(\mathbf A_r^\star)-\mathbf A_{r+1}^\star\big).
\label{eq:appendix-propagation-decomposition}
\end{align}
Applying the triangle inequality and the operator bound yields
\begin{equation}
D_{r+1}\leq\kappa_{H_r}e_r+\Delta_r(H_r),
\end{equation}
which proves \zcref{eq:overlap-bound}. Both inherited prediction error and the
padded tail are included before the Transformer is evaluated.

\paragraph{Overlap--padding accounting.}
This decomposition is not needed for the bound, but makes the source of
$\Delta_r(H_r)$ explicit. Let $\Delta_r^{\mathrm{ov}}$ and
$\Delta_r^{\mathrm{pad}}$ be the separately normalized RMS discrepancies on the
first $T-H_r$ and final $H_r$ coordinates of
$\mathcal S_{H_r}(\mathbf A_r^\star)-\mathbf A_{r+1}^\star$. Then
\begin{equation}
\label{eq:padding-drift-decomposition}
\Delta_r(H_r)^2
=\frac{T-H_r}{T}\big(\Delta_r^{\mathrm{ov}}\big)^2
+\frac{H_r}{T}\big(\Delta_r^{\mathrm{pad}}\big)^2.
\end{equation}
This is an exact RMS identity used only for attribution; the propagation and
endpoint bounds continue to operate on the complete chunk.

\subsection{Shared-Noise Attenuation}

\paragraph{Derivation.}
Suppressing round indices, the coupled complete-chunk interpolants satisfy
\begin{align}
\mathbf X_\sigma-\mathbf Y_\sigma^\star
&=(1-\sigma)\bar{\mathbf A}+\sigma\boldsymbol\epsilon
 -(1-\sigma)\mathbf A^\star-\sigma\boldsymbol\epsilon\\
&=(1-\sigma)(\bar{\mathbf A}-\mathbf A^\star).
\end{align}
Therefore
\begin{equation}
\|\mathbf X_\sigma-\mathbf Y_\sigma^\star\|_{\mathrm{RMS}}
=(1-\sigma)D.
\end{equation}
Inserting the actual full-flow intermediate state gives
\begin{align}
\|\mathbf X_\sigma-\mathbf X_\sigma^\star\|_{\mathrm{RMS}}
&\leq\|\mathbf X_\sigma-\mathbf Y_\sigma^\star\|_{\mathrm{RMS}}
+\|\mathbf Y_\sigma^\star-\mathbf X_\sigma^\star\|_{\mathrm{RMS}}\\
&\leq(1-\sigma)D+\eta_\sigma,
\end{align}
which proves \zcref{eq:true-intermediate-bound}. The defect $\eta_\sigma$ is
retained because the linear training interpolant need not coincide
sample-by-sample with the learned full-flow trajectory.

\subsection{One-Step Corrective Stability}

\paragraph{Derivation.}
Suppress round and observation indices. Let
$\{\mathbf X_t^\star:t\in[0,\sigma]\}$ be the complete-chunk ideal remaining
trajectory with $\mathbf X_0^\star=\mathbf A^\star$. Under our time convention,
\begin{equation}
\frac{d}{dt}\mathbf X_t^\star=v^\star(\mathbf X_t^\star,t),
\qquad
\mathbf A^\star=\mathbf X_\sigma^\star
-\int_0^\sigma v^\star(\mathbf X_t^\star,t)\,dt.
\end{equation}
Define the ideal one-step Euler endpoint
\begin{equation}
\mathbf A_{\mathrm E}^\star
\coloneqq\mathbf X_\sigma^\star
-\sigma v^\star(\mathbf X_\sigma^\star,\sigma).
\end{equation}
Adding and subtracting $F_{\sigma,\mathbf o}(\mathbf X_\sigma^\star)$ and
$\mathbf A_{\mathrm E}^\star$ gives
\begin{align}
\|\widehat{\mathbf A}-\mathbf A^\star\|_{\mathrm{RMS}}
&\leq\|F_{\sigma,\mathbf o}(\mathbf X_\sigma)
-F_{\sigma,\mathbf o}(\mathbf X_\sigma^\star)\|_{\mathrm{RMS}}\nonumber\\
&\quad+\|F_{\sigma,\mathbf o}(\mathbf X_\sigma^\star)
-\mathbf A_{\mathrm E}^\star\|_{\mathrm{RMS}}
+\|\mathbf A_{\mathrm E}^\star-\mathbf A^\star\|_{\mathrm{RMS}}.
\label{eq:corrective-decomposition}
\end{align}
Complete-chunk Lipschitz continuity bounds the first term by
$K_\sigma\|\mathbf X_\sigma-\mathbf X_\sigma^\star\|_{\mathrm{RMS}}$. The velocity
error assumption gives
\begin{equation}
\|F_{\sigma,\mathbf o}(\mathbf X_\sigma^\star)
-\mathbf A_{\mathrm E}^\star\|_{\mathrm{RMS}}
\leq\sigma\delta.
\end{equation}
For the last term, define
$\mathcal D_t v^\star=\frac{d}{dt}v^\star(\mathbf X_t^\star,t)$. Then
\begin{align}
\|\mathbf A_{\mathrm E}^\star-\mathbf A^\star\|_{\mathrm{RMS}}
&\leq\int_0^\sigma\int_t^\sigma
\|\mathcal D_s v^\star\|_{\mathrm{RMS}}\,ds\,dt\\
&\leq\frac{M}{2}\sigma^2.
\end{align}
Substitution into \zcref{eq:corrective-decomposition} followed by
\zcref{eq:true-intermediate-bound} yields
\begin{equation}
e_{r+1}\leq K_{\sigma,r+1}
\big((1-\sigma)D_{r+1}+\eta_{\sigma,r+1}\big)
+c_{\sigma,r+1},
\end{equation}
where $c_{\sigma,r+1}=\sigma\delta_{r+1}
+\tfrac12M_{r+1}\sigma^2$. This proves \zcref{eq:endpoint-bound} on the
complete chunk.

\paragraph{Distributional corollary.}
Let $\widehat\mu_A$ and $\mu_A^\star$ be the laws of the one-step and full-flow
chunks, and let $W_{2,\mathrm{RMS}}$ use the coordinate-normalized RMS ground
metric. Their construction under the same observation and base noise defines an
admissible coupling, so
\begin{equation}
W_{2,\mathrm{RMS}}(\widehat\mu_A,\mu_A^\star)
\leq\|\widehat{\mathbf A}-\mathbf A^\star\|_{\mathrm{RMS}},
\end{equation}
whose right-hand side is bounded above by \zcref{eq:endpoint-bound}.

\subsection{Sequential Replanning Stability}

\paragraph{Finite-round recursion.}
Combining \zcref{eq:overlap-bound,eq:endpoint-bound} gives
\begin{align}
e_{r+1}
&\leq K_{\sigma,r+1}\left[(1-\sigma)
\big(\kappa_{H_r}e_r+\Delta_r(H_r)\big)
+\eta_{\sigma,r+1}\right]+c_{\sigma,r+1}\\
&=\alpha_r e_r+\beta_r,
\end{align}
where
\begin{align}
\alpha_r&\coloneqq(1-\sigma)K_{\sigma,r+1}\kappa_{H_r},\\
\beta_r&\coloneqq K_{\sigma,r+1}
\big((1-\sigma)\Delta_r(H_r)+\eta_{\sigma,r+1}\big)
+c_{\sigma,r+1}.
\end{align}
This proves \zcref{eq:sequential-recursion}. Iteration gives the nonuniform
finite-round bound
\begin{equation}
\label{eq:nonuniform-recursion}
e_r\leq
\left(\prod_{j=0}^{r-1}\alpha_j\right)e_0
+\sum_{i=0}^{r-1}
\left(\prod_{j=i+1}^{r-1}\alpha_j\right)\beta_i,
\end{equation}
where an empty product equals one. This expression allows the measured
round-wise coefficients to vary.

\paragraph{Conditional uniform bound.}
If $\alpha_j\leq\bar\alpha<1$ and $\beta_j\leq\bar\beta$ uniformly over rounds,
then
\begin{align}
\label{eq:sequential-bound}
e_r
&\leq\bar\alpha^r e_0
+\bar\beta\sum_{k=0}^{r-1}\bar\alpha^k\\
&=\bar\alpha^r e_0
+\frac{1-\bar\alpha^r}{1-\bar\alpha}\bar\beta.
\end{align}
Taking $\limsup$ proves \zcref{eq:asymptotic-bound}. Thus the finite-round
expansion is general under the local bounds above, while the asymptotic result
uses the additional uniform condition.

\subsection{Sanity Checks}

\begin{itemize}[leftmargin=2em,itemsep=2pt,topsep=2pt]
    \item If $e_r=\Delta_r(H_r)=0$, the propagated prior mismatch is zero.
    \item If $\eta_{\sigma,r}=\delta_r=M_r=0$, endpoint error is controlled by
    $K_{\sigma,r}(1-\sigma)D_r$.
    \item At $\sigma=0$, no observation-conditioned correction is made.
    \item At $\sigma=1$, temporal inheritance disappears from the input.
    \item For $H_r=0$, $\kappa_{H_r}=1$; repeating the final action for larger
    $H_r$ produces the worst-case factor $\sqrt{H_r+1}$.
\end{itemize}

The directional diagnostics and measurement protocols for $\widehat K_r$ and
$\widehat\alpha_r=(1-\sigma)\kappa_{H_r}\widehat K_r$ are reported in
\zcref{tab:theory-diagnostics}.

\subsection{Empirical Validation of the Error Chain}

The error analysis requires temporal alignment to shorten the remaining path
to the full-flow trajectory. We test this directly against a 10-NFE teacher
under the same observation using full-chunk intermediate-state discrepancies,
\begin{equation*}
\begin{aligned}
I_{\mathrm{shift}}
&=\|\mathbf X_{\sigma,r}^{\mathrm{shift}}-
       \mathbf X_{\sigma,r}^{\star}\|_{\mathrm{RMS}},\\
I_{\mathrm{unshift}}
&=\|\mathbf X_{\sigma,r}^{\mathrm{unshift}}-
       \mathbf X_{\sigma,r}^{\star}\|_{\mathrm{RMS}},\\
I_{\mathrm{noise}}
&=\|\boldsymbol\epsilon-
       \mathbf X_{\sigma,r}^{\star}\|_{\mathrm{RMS}}.
\end{aligned}
\end{equation*}
Here $I_{\mathrm{unshift}}$ retains the previous chunk but ignores that the
planning window has advanced, separating temporal content from temporal
alignment in this diagnostic.

\begin{table}[H]
\centering
\small
\setlength{\tabcolsep}{5pt}
\begin{tabular}{lc}
\toprule
Quantity & Value\\
\midrule
$I_{\mathrm{shift}}$ median & $\mathbf{0.0893}$\\
$I_{\mathrm{unshift}}$ median & $0.2233$\\
$I_{\mathrm{noise}}$ median & $0.8474$\\
$I_{\mathrm{shift}}<I_{\mathrm{noise}}$ & $100.0\%$\\
$I_{\mathrm{shift}}<I_{\mathrm{unshift}}$ & $76.1\%$\\
\midrule
$\widehat K$: median / P90 / P95 & $.236/.904/1.114$\\
$\widehat K<1$ & $92.4\%$\\
$\widehat\alpha$: median / P90 / P95 & $.661/2.533/3.120$\\
$\widehat\alpha<1$ & $63.6\%$\\
\midrule
$D_{r+1}\leq B_{r+1}^{\mathrm{prior}}$ & $100.0\%$\\
Median $D_{r+1}/B_{r+1}^{\mathrm{prior}}$ & $0.892$\\
$e_{r+1}$ versus $e_r$ fit & $0.320e_r+0.0471$\\
Round-to-round fit $R^2$ & $0.105$\\
\bottomrule
\end{tabular}
\caption{Complete-chunk diagnostics on $1{,}374$ warm replans from 90
fixed-$H=18$ episodes; the round-to-round fit uses $1{,}284$ warm-to-warm pairs.
A 10-NFE teacher supplies the exact intermediate state at
$\sigma=0.357421875$. Here $\widehat K$ is the sampled directional endpoint
gain, $\widehat\alpha=(1-\sigma)\kappa_H\widehat K$, and
$B_{r+1}^{\mathrm{prior}}=\|\mathcal S_H(\widehat{\mathbf A}_r-
\mathbf A_r^\star)\|_{\mathrm{RMS}}+\Delta_r(H)$. These finite-sample
directional summaries are distinct from the uniform Lipschitz quantity and
round-wise condition in the conditional bound.}
\label{tab:theory-diagnostics}
\end{table}

Temporal alignment gives the smallest intermediate discrepancy: median $0.0893$
versus $0.2233$ for the unshifted state and $0.8474$ for noise. The sampled
endpoint gain satisfies $\widehat K<1$ on $92.4\%$ of replans, while the induced
complete-chunk coefficient satisfies $\widehat\alpha<1$ on $63.6\%$. The exact
prior bound contains every point with median ratio $0.892$. Across consecutive
replans, $e_{r+1}=0.320e_r+0.0471$ with $R^2=0.105$, summarizing a non-explosive
average trend amid substantial trajectory heterogeneity.\looseness=-1

\subsection{\texorpdfstring{\textcolor{black}{Frozen-Teacher Replay: Protocol and Numerical Audit}}{Frozen-Teacher Replay: Protocol and Numerical Audit}}
\label{app:frozen-teacher-replay}

\begin{figure}[H]
    \centering
    \begin{minipage}[t]{0.48\textwidth}
        \centering
        \includegraphics[width=\linewidth]{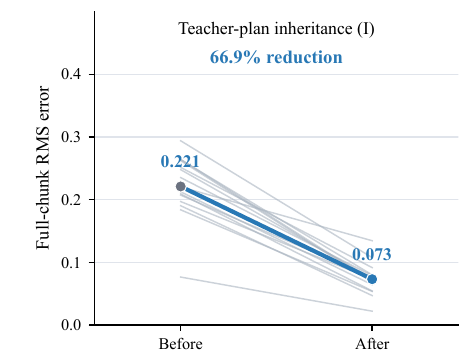}
    \end{minipage}\hfill
    \begin{minipage}[t]{0.48\textwidth}
        \centering
        \includegraphics[width=\linewidth]{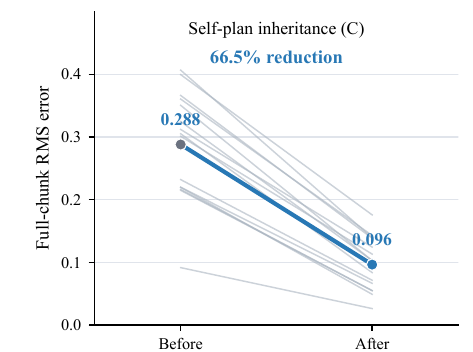}
    \end{minipage}
    \standardfigurecaptiongap
    \caption{\rebuttaladd{One-step correction in frozen-teacher offline replay.
    Left: independent teacher-plan inheritance (I). Right: continuous
    self-plan inheritance (C). Gray lines show task-level means; the highlighted
    points and lines show task-equal macro means before and after correction.
    Both branches use the same 150 teacher episodes and 1,691 replanning points.
    Error is the complete normalized $32\times14$ action-block RMS discrepancy
    to the teacher endpoint. Percentages are reductions in macro-average error.}}
    \label{fig:replay-correction}
\end{figure}

\begin{figure}[H]
    \centering
    \includegraphics[width=0.48\textwidth]{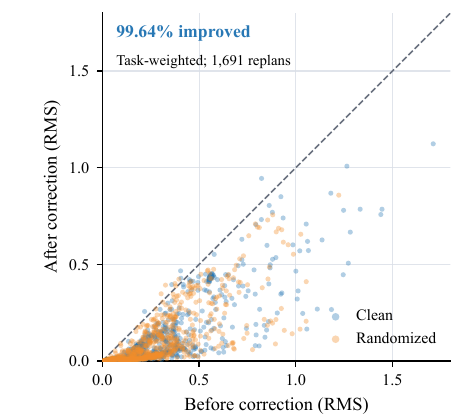}
    \standardfigurecaptiongap
    \caption{\rebuttaladd{Continuous self-plan inheritance in offline replay.
    Each point is one of 1,691 replans from branch C; colors distinguish clean
    and randomized teacher episodes. Points below the identity line have lower
    full-chunk RMS error after correction. The reported 99.64\% improvement
    frequency averages within episodes and then equally over conditions and
    tasks, rather than pooling all points. All replay points are retained.}}
    \label{fig:replay-continuous}
\end{figure}

\rebuttaladd{\paragraph{Recorded teacher and replay branches.}
We use the frozen standard FastWAM checkpoint with its native 10-NFE schedule,
scheduler shift 5, BF16 inference, a $32\times14$ action chunk, and fixed
execution horizon $H=24$. The 15 RoboTwin tasks each contribute five executed
teacher episodes under clean and randomized conditions (150 episodes total).
All executed outcomes, including teacher failures and timeouts, are retained.
The teacher's observations, conditioning, base Gaussian noise, action states,
and execution boundaries define 1,691 warm replanning points. The first
teacher plan initializes both branches. At each subsequent point, branch I
shifts and pads the preceding teacher endpoint; branch C shifts and pads its
own preceding one-step endpoint, without resets. Both use the native final
nonzero timestep, $\sigma=0.357421875$. Reconstructed native teacher final-step
outputs match their logged endpoints elementwise. Replay outputs never drive
the simulator, so the two branches receive exactly the same observations,
noise, and execution lengths.}

\rebuttaladd{\paragraph{Error and uncertainty.}
The primary error is RMS over the full normalized $32\times14$ action chunk,
measured before denormalization, gripper postprocessing, or clipping, relative
to the current teacher endpoint. We average within each episode, equally
across clean and randomized conditions within each task, and equally across
tasks. Relative reductions compare the resulting before and after macro means;
they are not means of per-point percentage reductions. Confidence intervals
use 4,000 hierarchical bootstrap replicates, resampling tasks and complete
episodes within task--condition groups. This preserves within-episode
correlations.}

\begin{table}[H]
\centering
\normalcolor
\small
\setlength{\tabcolsep}{5pt}
\begin{tabular}{llrrrr}
\toprule
Branch & Condition & Before & After & Reduction [95\% CI] & Improved (\%)\\
\midrule
I & Clean & 0.21951 & 0.07145 & 0.14807 [0.12740, 0.16787] & 99.66\\
C & Clean & 0.29336 & 0.10007 & 0.19330 [0.16783, 0.21854] & 99.47\\
I & Randomized & 0.22269 & 0.07496 & 0.14773 [0.12678, 0.16706] & 99.69\\
C & Randomized & 0.28275 & 0.09289 & 0.18986 [0.16302, 0.21622] & 99.81\\
I & Overall & 0.22110 & 0.07321 & 0.14790 [0.12779, 0.16692] & 99.67\\
C & Overall & 0.28806 & 0.09648 & 0.19158 [0.16578, 0.21557] & 99.64\\
\bottomrule
\end{tabular}
\caption{\rebuttaladd{Task-equal frozen-teacher replay statistics. Reduction
is the absolute decrease in RMS error, with a hierarchical-bootstrap 95\%
confidence interval. Each condition includes 75 episodes; clean and randomized
have 801 and 890 replanning points, respectively. Improved is the task-equal
frequency of lower error after correction.}}
\label{tab:replay-accuracy}
\end{table}

\rebuttaladd{\paragraph{Initialization and directional endpoint gains.}
Across all replanning points, the pooled median prior error is 0.15111 for I
and 0.22147 for C. The interpolation defect has median 0.005403; the median
intermediate-state discrepancies are 0.09833 and 0.14238. The corresponding
sampled endpoint directional gains have medians 0.24992 and 0.25507. The raw
initialization inequality has empirical coverage 100.00\% for I and 99.94\%
for C; BF16 mixing roundoff is measured explicitly in the numerical audit.
These endpoint ratios describe observed directions and are distinct from
independent Jacobian estimates.}

\rebuttaladd{\paragraph{Independent local Jacobian and integration audit.}
One anchor per episode is selected in advance by cycling through the
10/30/50/70/90\% positions of the warm sequence, independently of outcome or
error. At all 150 anchors, the same frozen BF16 action weights and recorded
conditioning are promoted to FP32 for a smooth audit map. We estimate local
Jacobian spectral norms with JVP/VJP power iterations at five segment nodes,
two initializations, and ten iterations; a predefined 15-anchor subset uses
nine nodes and twenty iterations. The median local gain estimate is 0.67152.
Refined integration starts from the same teacher intermediate state on the
final flow segment; refinement is checked from 20/40 steps and extended as
needed, with no unconverged references. Median native endpoint and FP32
integration residuals are 0.010868 and 0.010509, respectively.}

\rebuttaladd{The nominal direct and full numerical envelopes have empirical
coverage 99.33\% and 100.00\%. Adding explicitly measured native/FP32 endpoint
differences and, for the full envelope, initialization mixing roundoff yields
100.00\% coverage for both. These differences are measured pointwise rather
than fitted to coverage. The finite-node Jacobian estimate is not a certified
Lipschitz bound, and empirical envelope coverage is not a global guarantee.
The integration residual concerns the frozen learned field; it does not
identify error relative to an unknown ideal velocity field.}

\rebuttaladd{\paragraph{Propagation along the native replay chain.}
The native BF16 continuous chain provides 1,541 valid direction gains and
150 invalid near-zero-denominator cases, which are reported separately. The
pooled median gain is 0.35571, with P90/P95/max of 0.97661/1.33379/7.48080;
the task-equal fraction below one is 91.34\%. Complete valid windows of length
three and five number 1,247 and 989. Their pooled median gain products are
0.02769 and 0.003606, respectively; task-equal fractions with product below
one are 99.12\% [97.90\%, 99.87\%] and 99.63\% [99.07\%, 100.00\%]. Windows
never cross episode boundaries or invalid gains. These finite-window
measurements describe directional propagation on recorded teacher
observations, complementing the separate closed-loop rollout analysis.}

\subsection{Why We Use the Last FastWAM Timestep}
\label{app:sigma-choice}

FastWAM's 10-NFE schedule ends with the nonzero timestep
$\sigma=0.357421875\approx 5/14$. We inherit this value directly: under our premise,
the time-aligned prior already lies near the next action distribution and should
therefore traverse only the final segment of the pretrained flow. The value is
fixed before downstream evaluation and is not selected by a task-level search.

To characterize sensitivity, we evaluate fixed-$H=24$ warm-start one-step
inference on RoboTwin \texttt{open\_microwave} under the clean condition, using
20 closed-loop episodes per timestep. The sweep in
\zcref{tab:sigma-sweep} is broad and non-monotonic: too little perturbation
leaves insufficient room for observation-conditioned correction, whereas too
much progressively erases the temporal prior.

\begin{table}[H]
\centering
\small
\setlength{\tabcolsep}{8pt}
\begin{tabular}{cc}
\toprule
$\sigma$ & Success rate\\
\midrule
$0.10$ & $5\%\relloss{-70}$\\
$0.35$ & $75\%$\\
$0.50$ & $85\%\relgain{+10}$\\
$0.75$ & $85\%\relgain{+10}$\\
$0.90$ & $55\%\relloss{-20}$\\
\bottomrule
\end{tabular}
\caption{Closed-loop perturbation-timestep sensitivity on RoboTwin
\texttt{open\_microwave}/clean with fixed $H=24$ and warm-start one-step
inference. Each setting contains 20 episodes; small signed values are percentage-point differences
from the deployed-schedule approximation $\sigma=0.35$.}
\label{tab:sigma-sweep}
\end{table}

The best observed settings in this sweep are $\sigma=0.50$ and $0.75$, rather
than the deployed $0.357421875$ (approximated by the $0.35$ row). Thus, the main
configuration reflects the pretrained FastWAM schedule, not a perturbation
strength optimized for this benchmark.

\section{\texorpdfstring{\textcolor{black}{Cross-Model and Environment Generalization: Protocols and Full Results}}{Cross-Model and Environment Generalization: Protocols and Full Results}}
\label{app:generalization-protocol}

\rebuttaladd{\paragraph{Frozen models and inference budgets.}
Standard inference starts each plan from noise and uses ten network function
evaluations. Each accelerated variant generates its first plan with ten
NFEs, then shifts its previous plan by the actual executed horizon, pads with
the last action, and re-enters the frozen flow for one or two updates. For RoboTwin-15, fixed and attention variants use the same re-entry
parameter and update budget. Attention changes the execution horizon with
diagonal-window radius $\rho=2$.
No model is retrained. Re-entry noise strength and the scheduler shift are
separate parameters. The standard and accelerated results in this section
are compared within each evaluated checkpoint and configuration. In
particular, the $\pi_{0.5}$ results here are distinct from the published
$\pi_{0.5}$ reference row in \zcref{tab:main-results}.}

\rebuttaladd{\paragraph{RoboTwin-15.}
Each method is evaluated on 15 tasks under clean and randomized conditions,
with 20 episodes per task--condition (300 per condition, 600 total). Both
models predict 32-action chunks. Standard and fixed variants execute $H=24$;
attention selects $H\in[16,24]$. FasterWAM uses scheduler shift 5 and the last
segment of its native ten-step schedule, with BF16 re-entry strength
$\sigma=0.357421875$. For $\pi_{0.5}$, standard and first-plan inference use
uniform ten-step integration; subsequent accelerated updates use
$\sigma=0.7$. The three $\pi_{0.5}$ campaigns independently screen feasible
environment seeds and generate instructions, so they are not paired by
episode. Reported differences are observed success-rate differences.}

\begin{table}[H]
\centering
\normalcolor
\small
\setlength{\tabcolsep}{6pt}
\begin{tabular}{llcrrr}
\toprule
Model & Variant & NFE & Clean & Randomized & Overall\\
\midrule
FasterWAM & Standard & $10\to10$ & 88.33 & 83.67 & 86.00\\
FasterWAM & Ours, fixed & $10\to1$ & 85.33 & 81.33 & 83.33\\
FasterWAM & Ours, attention & $10\to1$ & 85.00 & 86.33 & 85.67\\
\midrule
$\pi_{0.5}$ & Standard & $10\to10$ & 22.67 & 14.67 & 18.67\\
$\pi_{0.5}$ & Ours, fixed & $10\to1$ & 20.33 & 19.33 & 19.83\\
$\pi_{0.5}$ & Ours, attention & $10\to1$ & 22.67 & 22.67 & 22.67\\
\bottomrule
\end{tabular}
\caption{\rebuttaladd{Full cross-model RoboTwin-15 success rates (\%). Every
row contains 600 episodes. Total successful episodes for the three variants
are 516/500/514 for FasterWAM and 112/119/136 for $\pi_{0.5}$.}}
\label{tab:generalization-robotwin}
\end{table}

\rebuttaladd{\paragraph{$\pi_{0.5}$ on LIBERO.}
We use the official LIBERO checkpoint, predict ten-action chunks, and execute
$H=5$ without attention-based horizon selection. Each of the four suites
contains ten tasks with 50 episodes per task (500 per suite, 2,000 total).
Standard inference uses uniform ten-step integration. The accelerated variant
uses ten steps for the first plan and one update at $\sigma=0.7$ thereafter,
applying re-entry to the full normalized action including the gripper.
The standard 2,000-episode result includes 140 previously completed episodes
whose weights and configuration were verified before reuse, with no double
counting. All 2,000 accelerated episodes are newly executed. The parameter
$\sigma=0.7$ is selected using two tasks per suite and ten episodes per task
(80 combinations). Those combinations overlap with the full evaluation:
72/80 succeed in the overlapping portion and 1,849/1,920 (96.30\%) in the
remaining portion. The full 2,000-episode score therefore includes parameter
selection cases.}

\begin{table}[H]
\centering
\normalcolor
\small
\setlength{\tabcolsep}{6pt}
\begin{tabular}{lcrrrrr}
\toprule
Variant & NFE & Spatial & Object & Goal & Long & Overall\\
\midrule
Standard & $10\to10$ & 95.80 & 95.60 & 89.40 & 77.80 & 89.65\\
Ours, fixed & $10\to1$ & 99.00 & 97.40 & 97.00 & 90.80 & 96.05\\
\bottomrule
\end{tabular}
\caption{\rebuttaladd{$\pi_{0.5}$ LIBERO success rates (\%). Suite success
counts are 479/478/447/389 for standard inference and 495/487/485/454 for
one-step temporal reuse, each out of 500 episodes.}}
\label{tab:generalization-libero}
\end{table}

\rebuttaladd{\paragraph{FasterWAM on LIBERO-Plus.}
Standard and attention variants use the same manifest of 168 task variants,
with 42 per
suite and official initial-state index 0 for every variant. This is a subset
evaluation with one initial state per variant. The prediction chunk is 32;
standard inference executes $H=10$, while attention selects
$H\in[8,12]$. The attention variant uses the last two segments of the
native ten-step schedule with shift 5, rather than a separately constructed
two-step schedule. The BF16 re-entry strength is $0.5546875$, and model
evaluation times are 556 and 358 on the 1000-scale convention. Re-entry
applies to all seven action dimensions including the gripper.}

\begin{table}[H]
\centering
\normalcolor
\small
\setlength{\tabcolsep}{5pt}
\begin{tabular}{lcrrrrr}
\toprule
Variant & NFE & Spatial & Object & Goal & Long & Overall\\
\midrule
Standard & $10\to10$ & 71.43 & 85.71 & 69.05 & 78.57 & 76.19\\
Ours, attention & $10\to2$ & 64.29 & 88.10 & 73.81 & 76.19 & 75.60\\
\bottomrule
\end{tabular}
\caption{\rebuttaladd{FasterWAM LIBERO-Plus subset success rates (\%). Each
suite has 42 variants. Overall counts are 128/168 and 127/168 for standard
and attention variants, respectively.}}
\label{tab:generalization-liberoplus}
\end{table}

\section{Complete Experimental Protocol}
\label{app:experimental-protocol}

\paragraph{Benchmarks and accepted seeds.}
We evaluate 100 episodes for each of 50 RoboTwin tasks under clean and
randomized conditions (10,000 total), and 50 episodes for each of 40 LIBERO
tasks across its four suites (2,000 total). RoboTwin filters initializations
through an expert solvability check, so forcing identical raw seeds across
independently evaluated policies can invalidate an episode; we use accepted-seed
pairing where matching episodes are available.

\rebuttaladd{RoboTwin's standard evaluation setup does not provide strict
cross-policy episode pairing by nominal random seed. Its evaluation unit is
an episode accepted by the expert feasibility check: independently executed
campaigns perform their own feasibility filtering and seed searches, so the
same raw seed is not a valid guarantee of identical accepted episodes.
Accordingly, we follow the benchmark's accepted-episode protocol, fix the
FastWAM policy-noise seed to 42, and evaluate across varying accepted
environment initializations. Comparisons use the same task--condition counts;
paired statistics are reported where accepted-seed matching has been explicitly
verified. Uncertainty is estimated over accepted episodes by stratified
bootstrap. The latency campaign uses eight RoboTwin tasks, two conditions,
and five episodes per task--condition--method cell (80 episodes per method);
its full configuration is reported in App.~\ref{app:table-configurations}.}

\paragraph{Inference and timestep.}
We use the released pretrained FastWAM without changing its architecture,
objective, or parameters. We directly adopt the last nonzero timestep of its
original 10-NFE trajectory, fixed across all tasks and episodes, rather than
tuning perturbation strength downstream. Its exact value and closed-loop
sensitivity are reported in \zcref{app:sigma-choice}.

\paragraph{Attention search and comparisons.}
We search positions 12--24 on RoboTwin and 8--10 on LIBERO, smooth diagonal
attention with radius $\rho=2$, and select its local minimum using
\zcref{eq:dynamic-horizon}. Besides standard FastWAM, \emph{Fresh Noise + 1
NFE} removes temporal reuse, \emph{Direct Prior Reuse} removes noise-perturbed
flow re-entry, and the full method is evaluated with fixed and attention-guided
horizons on both benchmarks under the same inference settings.

\begin{figure}[H]
\centering
\includegraphics[width=0.92\linewidth]{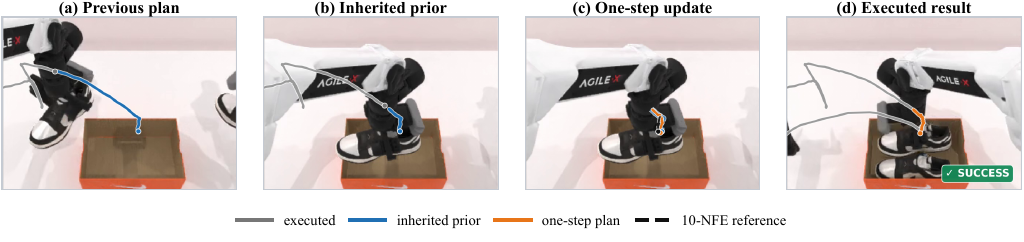}
\caption{\raggedright RoboTwin rollout across consecutive replans. After the current prefix
is executed, the remaining future is aligned and corrected in one NFE while
staying close to the same-seed 10-NFE reference; the corrected plan is then
carried into the successful continuation.}
\label{fig:plan-inheritance}
\end{figure}

Because a shorter horizon creates more planning calls while the bootstrap is
amortized over the episode, we report per-plan NFE, realized horizon, and
synchronized latency together. These expose the closed-loop cost that the
nominal one-step update alone does not. The measured speedups therefore reflect
the complete online planning path rather than an isolated decoder call.

\section{Table-by-Table Experimental Configurations}
\label{app:table-configurations}

This section disambiguates evaluation campaigns that share a task subset but
use different episode budgets. Unless stated otherwise, RoboTwin uses both
clean and randomized conditions, the frozen FastWAM checkpoint, policy seed
42, accepted-environment seed search beginning at 4,300,000, action chunks of
length 32, and $\sigma=0.357421875$. Our warm-start variants use 10 NFEs for
the first plan and one NFE thereafter. Published comparison rows are copied
from their cited sources and are not treated as episode-paired with our runs.

\paragraph{Exact RoboTwin subsets.}
The randomly selected 15-task subset used in \zcref{tab:prior-ablation,tab:attention-results,
tab:dynamic-replanning,tab:theory-diagnostics} contains
\nolinkurl{move_stapler_pad}, \nolinkurl{blocks_ranking_size},
\nolinkurl{place_dual_shoes}, \nolinkurl{place_mouse_pad},
\nolinkurl{place_a2b_right}, \nolinkurl{place_object_basket},
\nolinkurl{place_object_stand}, \nolinkurl{turn_switch}, \nolinkurl{place_fan},
\nolinkurl{dump_bin_bigbin}, \nolinkurl{adjust_bottle},
\nolinkurl{hanging_mug}, \nolinkurl{handover_block},
\nolinkurl{open_microwave}, and \nolinkurl{beat_block_hammer}. The latency
subset used in \zcref{tab:latency-main,tab:latency-full} is the first seven
tasks in this list plus \nolinkurl{place_fan}.

\paragraph{\zcref{tab:main-results}: main benchmark results.}
Our RoboTwin rows cover 50 tasks, two conditions, and 100 episodes per
task--condition cell (10,000 episodes per method). Fixed replanning uses
$H=24$; attention searches $H\in[12,24]$ with radius $\rho=2$. Our LIBERO rows
cover all 40 tasks across Spatial, Object, Goal, and Long, with 50 episodes per
task (2,000 per method); fixed replanning uses $H=10$ and attention searches
$H\in[8,10]$. All other rows are published reference values.

\paragraph{\zcref{tab:prior-ablation}: structural ablations.}
The RoboTwin portion is a small-sample ablation campaign on the 15-task subset:
15 tasks $\times$ 2 conditions $\times$ 20 episodes, or 600 episodes per
variant. The full method and Direct Prior use a $10\!\to\!1$ schedule with
$H=24$; the original Fresh Noise variant discards temporal reuse and uses
one NFE at every plan.
The LIBERO portion uses 40 tasks $\times$ 50 episodes, or 2,000 episodes per
variant, with $H=10$. FastWAM values are published references rather than rows
from these 20-episode RoboTwin campaigns.

\rebuttaladd{The added Fresh Noise $10\to1$ control generates the first plan
with ten NFEs and uses one NFE from pure Gaussian noise at every subsequent
plan, with no inherited action prior. It uses the same frozen FastWAM and
fixed execution horizons as Ours, fixed ($H=24$ on RoboTwin and $H=10$ on
LIBERO). RoboTwin has 333/600 successes: 163/300 clean and 170/300 randomized.
For LIBERO, the adopted 2,000-episode aggregate combines the second runs for
Spatial, Object, and Long with the first Goal run, which was not repeated.
Suite counts are 485/500, 498/500, 476/500, and 462/500, respectively, totaling
1,921/2,000 (96.05\%). This is a cross-run suite aggregate rather than one
newly executed full campaign. Gaussian generation is reset to seed 42 at each
plan; starting from noise does not imply a different policy seed per plan.}

\paragraph{\zcref{tab:attention-results}: fixed versus attention-guided
replanning.}
The full RoboTwin block contains 10,000 episodes per row. The RoboTwin2.0-15
block contains 100 episodes in each of 30 task--condition cells, or 3,000 per
row, for fixed $H\in\{12,18,24\}$ and attention $H\in[12,24]$. These aggregate
rows come from completed campaigns; accepted-seed pairing is available only
for the separately reported 2,738 shared episodes between fixed $H=18$ and
attention. The attention aggregate contains 2,545/3,000 successful episodes
(84.83\%). The LIBERO block uses 2,000 episodes per row.

\paragraph{\zcref{tab:dynamic-replanning}: dynamic-rule ablation.}
This is a separate small-sample campaign on the same 15 tasks: 20 episodes per
task--condition cell and 600 episodes per rule. All rules use the same frozen
checkpoint and first-plan 10-NFE bootstrap followed by one-NFE warm updates.
PACE-inspired searches $H\in[10,24]$; tuned AutoHorizon and our attention rule
search $H\in[12,24]$; the official AutoHorizon row retains its released
threshold. Campaign seeds are not asserted to be episode-paired, so the table
supports a matched-scale ablation comparison, not a paired significance claim.

\paragraph{\zcref{tab:latency-main,tab:latency-full}: latency.}
Both tables summarize the same balanced latency campaign: eight tasks, two
conditions, five episodes per task--condition--method cell, 80 episodes per
method, and 480 episodes across six methods. Runs use batch size one, bf16, and
three NVIDIA A800-SXM4-80GB GPUs with one worker per GPU. All 7,041 planner
calls are CUDA-synchronized. \zcref{tab:latency-main} shows four central rows;
\zcref{tab:latency-full} reports all six methods and the component breakdown.

\paragraph{\zcref{tab:theory-diagnostics}: teacher diagnostics.}
The diagnostic uses 90 fixed-$H=18$ episodes from the 15-task subset and all
1,374 resulting warm replans. At each replan, a same-state 10-NFE teacher is
evaluated and its exact intermediate state at $\sigma=0.357421875$ is saved.
Reported distances use normalized RMS over the complete $T=32$ action chunk;
the round-to-round fit uses the 1,284 warm-to-warm pairs. These are replan-level
diagnostics, not additional success-rate episodes.

\paragraph{\zcref{tab:sigma-sweep}: timestep sensitivity.}
This ablation contains five independent settings on RoboTwin
\texttt{open\_microwave}/clean, each with 20 closed-loop episodes, fixed
$H=24$, and one-NFE warm updates after bootstrap (100 episodes total). The
$\sigma=0.35$ row approximates the deployed $0.357421875$ schedule. Because it
is a one-task, 20-episode-per-setting sensitivity study, it is not used as a
main benchmark estimate.

\paragraph{\zcref{tab:robotwin-per-task}: complete task breakdown.}
The Ours columns are the same attention-guided full RoboTwin campaign used in
\zcref{tab:main-results}: 50 tasks, clean and randomized conditions, and 100
episodes per cell (10,000 total). FastWAM and the remaining baseline columns
are reproduced from the cited FastWAM comparison table; signed differences are
computed task-by-task against the corresponding published FastWAM cell.

\section{Latency Protocol and Full Results}
\label{app:latency-details}

We measure the complete inference path with CUDA synchronization, including
observation preprocessing, model execution, temporal-prior construction,
attention extraction when used, horizon selection, and action postprocessing.
Environment stepping, video and artifact logging, and evaluation I/O are
excluded. The balanced subset contains eight RoboTwin tasks under clean and
randomized conditions, with five episodes per task--condition--method cell: 80
episodes per method and 480 episodes in total. All runs use batch size one and
bf16 on three NVIDIA A800-SXM4-80GB GPUs, with exactly one worker assigned to
each GPU. Every one of the 7,041 recorded planner calls passes the schedule and
sample-count validation.

\begin{table}[H]
\centering
\scriptsize
\setlength{\tabcolsep}{3.2pt}
\resizebox{\textwidth}{!}{%
\begin{tabular}{lcccccccc}
\toprule
Method & Schedule & Bootstrap (ms) & Update (ms) & Amortized (ms) & Calls/ep & Plan (s/ep) & Plan (ms/step) & Memory (GiB)\\
\midrule
FastWAM native & $10\!\to\!10$ & -- & 590.6 & 590.6 & 11.54 & 6.814 & 25.676 & 24.801\\
Fresh Noise & $1\!\to\!1$ & -- & 144.1\relgain{$-446.5$} & 144.1\relgain{$-446.5$} & 13.93\relloss{$+2.39$} & 2.007\relgain{$-4.807$} & 6.152\relgain{$-19.524$} & 24.801\\
Direct Prior & $10\!\to\!1$ & 542.6 & 144.0\relgain{$-446.6$} & 164.2\relgain{$-426.4$} & 19.79\relloss{$+8.25$} & 3.249\relgain{$-3.565$} & 6.993\relgain{$-18.683$} & 24.802\relloss{$+0.001$}\\
Ours, fixed $H=24$ & $10\!\to\!1$ & 544.1 & 144.4\relgain{$-446.2$} & 176.5\relgain{$-414.1$} & 12.44\relloss{$+0.90$} & 2.195\relgain{$-4.619$} & 7.680\relgain{$-17.996$} & 24.797\relgain{$-0.004$}\\
Ours, fixed $H=18$ & $10\!\to\!1$ & 541.0 & 143.8\relgain{$-446.8$} & 169.6\relgain{$-421.0$} & 15.45\relloss{$+3.91$} & 2.620\relgain{$-4.194$} & 9.677\relgain{$-15.999$} & 24.802\relloss{$+0.001$}\\
Ours, attention & $10\!\to\!1$ & 564.4 & 157.9\relgain{$-432.7$} & 185.2\relgain{$-405.4$} & 14.88\relloss{$+3.34$} & 2.755\relgain{$-4.059$} & 10.571\relgain{$-15.105$} & 24.802\relloss{$+0.001$}\\
\bottomrule
\end{tabular}%
}
\caption{Full latency breakdown. Small signed values are differences from
FastWAM in the units of each column; lower is better except for memory, where
the differences are negligible. Bootstrap has no like-for-like FastWAM value.
Bootstrap and update report the first planner call and subsequent calls
separately; amortized latency pools both. Planning time per episode and per
environment step additionally expose the cost of each method's realized
replanning frequency.}
\label{tab:latency-full}
\end{table}

For attention-guided inference, stratified-bootstrap 95\% confidence intervals
are $[183.28,187.34]$ ms for amortized call latency, $[2.582,2.943]$ seconds for
planning time per episode, and $[10.358,10.805]$ ms per environment step. The
corresponding FastWAM intervals are $[589.10,592.06]$ ms,
$[6.115,7.554]$ seconds, and $[25.510,25.877]$ ms. Within an attention-guided
call, temporal-prior construction, attention extraction, horizon selection,
preprocessing, and postprocessing average 0.153, 10.152, 0.068, 4.974, and
0.208 ms, respectively.\looseness=-1

\section{Statistical and Baseline Details}
\label{app:statistical-details}

\paragraph{Attention implementation.}
We reconstruct action-to-action attention from the final denoising model call,
average over all ActionDiT layers and heads, retain the normalized
$32\times32$ action block, and normalize each row. The selector evaluates the
centered five-token diagonal score for every integer horizon in the stated
search interval and returns its global minimum; equal scores choose the smaller
horizon. Exact attention hooks, index checks, and warm-start state management
are provided in the supplementary implementation.

\paragraph{PACE-inspired baseline.}
For each arm, we compute the RMS velocity over its six joints; gripper
coordinates are excluded. We apply edge-replicated Gaussian smoothing with
standard deviation 2 and window length 9, then detect valleys with minimum
separation 10. For each task, the acceptance threshold is the fifth percentile
of positive finite valley prominences collected from 550 training
demonstrations (50 clean and 500 randomized), without using evaluation success.
At test time, the last accepted valley in $H\in[10,24]$ sets the execution
horizon, with $H=24$ as fallback. The first accepted valley after $H$ sets the
end of the inherited segment; if none exists, the segment ends at action 32.

\paragraph{Adapted AutoHorizon baseline.}
The tuned variant uses the same final-call ActionDiT attention and
$10\!\rightarrow\!1$ warm-start schedule as our method. Its bidirectional soft
pointer is restricted to $H\in[12,24]$, with
\texttt{hold\_thr}$=0.5$, \texttt{max\_entropy\_q}$=0.9$, and
\texttt{run\_len}$=1$. An unreliable plateau, an out-of-range pointer, or full
bidirectional coverage falls back to $H=24$. The separately reported official
variant retains the released threshold \texttt{hold\_thr}$=0.3$.

\paragraph{Uncertainty and error summaries.}
Latency intervals use 4,000 episode-bootstrap replicates with random seed
4,300,000. Episodes are resampled within each task--condition stratum, and the
2.5th and 97.5th percentiles form the reported 95\% interval. The
round-to-round diagnostic in \zcref{fig:error-propagation-main} contains 1,284
matched consecutive-replan pairs and reports the fitted affine relation together
with its intercept. For \zcref{fig:error-progress-main}, normalized episode
progress is divided into ten equal-width bins. The plot contains 869 replan
observations from successful episodes and 505 from failed episodes; each point
is the bin mean and each error bar is the sample standard error
$s/\sqrt{n}$.

\subsection{\texorpdfstring{\textcolor{black}{Additional RoboTwin-15 Baseline Comparisons}}{Additional RoboTwin-15 Baseline Comparisons}}
\label{app:fastwam-baselines}

\rebuttaladd{Each RoboTwin-15 configuration uses the same frozen FastWAM
checkpoint and 600 episodes (300 clean, 300 randomized) on an NVIDIA A800 GPU
(40 GB). Fixed variants use $H=24$, and Attention InstantWAM selects $H$
online. Mean model inference latency pools all calls, with the first call
and subsequent updates also reported separately.}

\rebuttaladd{Our FastWAM adaptation of RTI-DP \citep{duan2025rtidp} bootstraps
with ten solver steps and directly initializes each truncated $K$-step
update from the shifted and padded plan, for $K\in\{1,2,3,4\}$. The original
RTI-DP replans after each action. Our $C^3$ache reimplementation
\citep{zhao2026c3ache} starts each plan from Gaussian noise and reuses
residuals at corresponding steps of the native ten-step solver. We report
its lowest-latency tested configuration.}

\begin{table}[H]
\centering
\small
\setlength{\tabcolsep}{3.4pt}
{\normalcolor
\begin{tabular*}{\textwidth}{@{\extracolsep{\fill}}lccccccc@{}}
\toprule
Method & Horizon & \multicolumn{3}{c}{Success (\%)} & \multicolumn{3}{c}{Latency (ms/call)}\\
\cmidrule(lr){3-5}\cmidrule(l){6-8}
 & & Clean & Rand. & Overall & First & Update & Mean\\
\midrule
RTI-DP-style, $K=1$ & 24 & 46.00 & 45.33 & 45.67 & 538.39 & 134.96 & 153.85\\
RTI-DP-style, $K=2$ & 24 & 48.33 & 46.00 & 47.17 & 535.73 & 177.10 & 194.37\\
RTI-DP-style, $K=3$ & 24 & 51.00 & 51.33 & 51.17 & 539.89 & 220.94 & 237.01\\
RTI-DP-style, $K=4$ & 24 & 48.00 & 51.67 & 49.83 & 536.33 & 262.07 & 275.90\\
\midrule
$C^3$ache (reimplementation) & 24 & 86.33 & 79.67 & 83.00 & 540.33 & 225.29 & 249.50\\
InstantWAM, fixed & 24 & 84.33 & 80.67 & 82.50 & 537.96 & 136.05 & 164.69\\
InstantWAM, attention & Adaptive & \textbf{88.67} & \textbf{84.67} & \textbf{86.67} & 640.62 & 145.53 & 175.73\\
\bottomrule
\end{tabular*}
}
\caption{\rebuttaladd{Closed-loop success and inference latency on RoboTwin-15
(600 episodes per row).}}
\label{tab:fastwam-baselines}
\end{table}

\rebuttaladd{\textbf{Direct initialization.}
At $H=24$ and one evaluation per update, InstantWAM achieves 82.50\%
success versus 45.67\% for RTI-DP-style, at update latencies of 136.05 and
134.96 ms. The best RTI-DP-style setting ($K=3$) reaches 51.17\% at 237.01 ms
per call. Fixed InstantWAM is 31.33 points higher at 164.69 ms per call.}

\rebuttaladd{\textbf{Residual caching and action-plan reuse.}
At $H=24$, InstantWAM succeeds in 495/600 episodes (82.50\%) and $C^3$ache
in 498/600 (83.00\%). Fixed InstantWAM reduces mean and update latency by
34.0\% and 39.6\%, respectively. Attention InstantWAM reaches 86.67\% at
175.73 ms per call with online horizon selection.}

\subsection{\texorpdfstring{\textcolor{black}{How Scaling and Noise Affect Flow Re-entry}}{How Scaling and Noise Affect Flow Re-entry}}
\label{app:reentry-ablation}

\rebuttaladd{Let $\mathbf P=\bar{\mathbf A}_{r+1}$ denote the aligned and
padded plan. On the linear training path, fixing a clean endpoint $\mathbf a$
gives a Gaussian intermediate state with mean $(1-\sigma)\mathbf a$ and
covariance $\sigma^2\mathbf I$. Using $\mathbf P$ as the endpoint estimate,
we vary its coefficient and the injected noise independently.
Table~\ref{tab:reentry-moments} gives the resulting inputs to the frozen
velocity field at the same timestep and under the same current observation.}

\begin{table}[H]
\centering\small
{\normalcolor
\begin{tabular*}{\linewidth}{@{\extracolsep{\fill}}llll@{}}
\toprule
Construction & Input to frozen velocity field & Conditional mean & Conditional covariance\\
\midrule
Direct Prior & $\mathbf P$ & $\mathbf P$ & $\mathbf 0$\\
Scaling only & $(1-\sigma)\mathbf P$ & $(1-\sigma)\mathbf P$ & $\mathbf 0$\\
Noise only & $\mathbf P+\sigma\boldsymbol\epsilon$ & $\mathbf P$ & $\sigma^2\mathbf I$\\
Full Reentry & $(1-\sigma)\mathbf P+\sigma\boldsymbol\epsilon$ & $(1-\sigma)\mathbf P$ & $\sigma^2\mathbf I$\\
\bottomrule
\end{tabular*}}
\caption{\rebuttaladd{Four constructions at re-entry time $\sigma$. Moments
condition on $\mathbf P$ and average over the noise drawn at this update,
$\boldsymbol\epsilon\sim\mathcal N(\mathbf 0,\mathbf I)$.}}
\label{tab:reentry-moments}
\end{table}

\begin{table}[H]
\centering\small
{\normalcolor
\begin{tabular*}{\linewidth}{@{\extracolsep{\fill}}lrrr@{}}
\toprule
Construction & Clean & Randomized & Overall\\
\midrule
Direct Prior & 46.00 & 45.33 & 45.67\\
Scaling only & 83.67 & 77.00 & 80.33\\
Noise only & 21.67 & 25.00 & 23.33\\
Full Reentry & \textbf{84.33} & \textbf{80.67} & \textbf{82.50}\\
\bottomrule
\end{tabular*}}
\caption{\rebuttaladd{RoboTwin-15 closed-loop success (\%) over 300 clean
and 300 randomized episodes per row. All four variants use the same frozen
FastWAM, shift-and-pad rule, $H=24$, and $10\!\to\!1$ schedule, with
$\sigma=0.357421875$ at each update.}}
\label{tab:reentry-success}
\end{table}

\rebuttaladd{Scaling alone recovers approximately 94\% of the observed gain
from Direct Prior to Full Reentry. The effect of noise depends on the center:
adding it around $\mathbf P$ lowers success from 45.67\% to 23.33\%, while
adding the same noise amplitude around $(1-\sigma)\mathbf P$ raises success
from 80.33\% to 82.50\%. This last gain is larger under randomization
(77.00\% to 80.67\%) than under clean conditions (83.67\% to 84.33\%).
Together with the refinement sweep in Table~\ref{tab:fastwam-baselines},
these comparisons explain why correcting the initial center has a larger
effect here than spending additional evaluations on direct initialization.}

\section{Claim Scope}

Taken together, the results establish a three-part claim about the frozen WAM:
temporal alignment supplies a closer source state, flow re-entry usually reduces
its endpoint discrepancy under the latest observation, and repeated correction
shows a non-explosive average trend over the measured trajectories. Structural
ablations and matched-teacher diagnostics isolate these components rather than
attributing the gain to one-step inference alone.

The evidence does not establish a universal temporal boundary. In particular,
the paired confidence interval includes zero; the attention result is therefore
narrower: online selection recovers the strong earlier-replanning regime and
reduces the realized horizon without a detected task-level loss. Additional
evaluations on FasterWAM and $\pi_{0.5}$ extend the inference principle across
model architectures, including attention-guided replanning on RoboTwin-15;
the LIBERO-Plus subset further tests environment variation. Validation on
physical robots remains future work.

\raggedbottom
\section{Cross-Horizon and Cross-Task Attention Patterns}
\label{app:attention-visualizations}

\begin{figure}[H]
    \centering
    \includegraphics[width=0.98\textwidth]{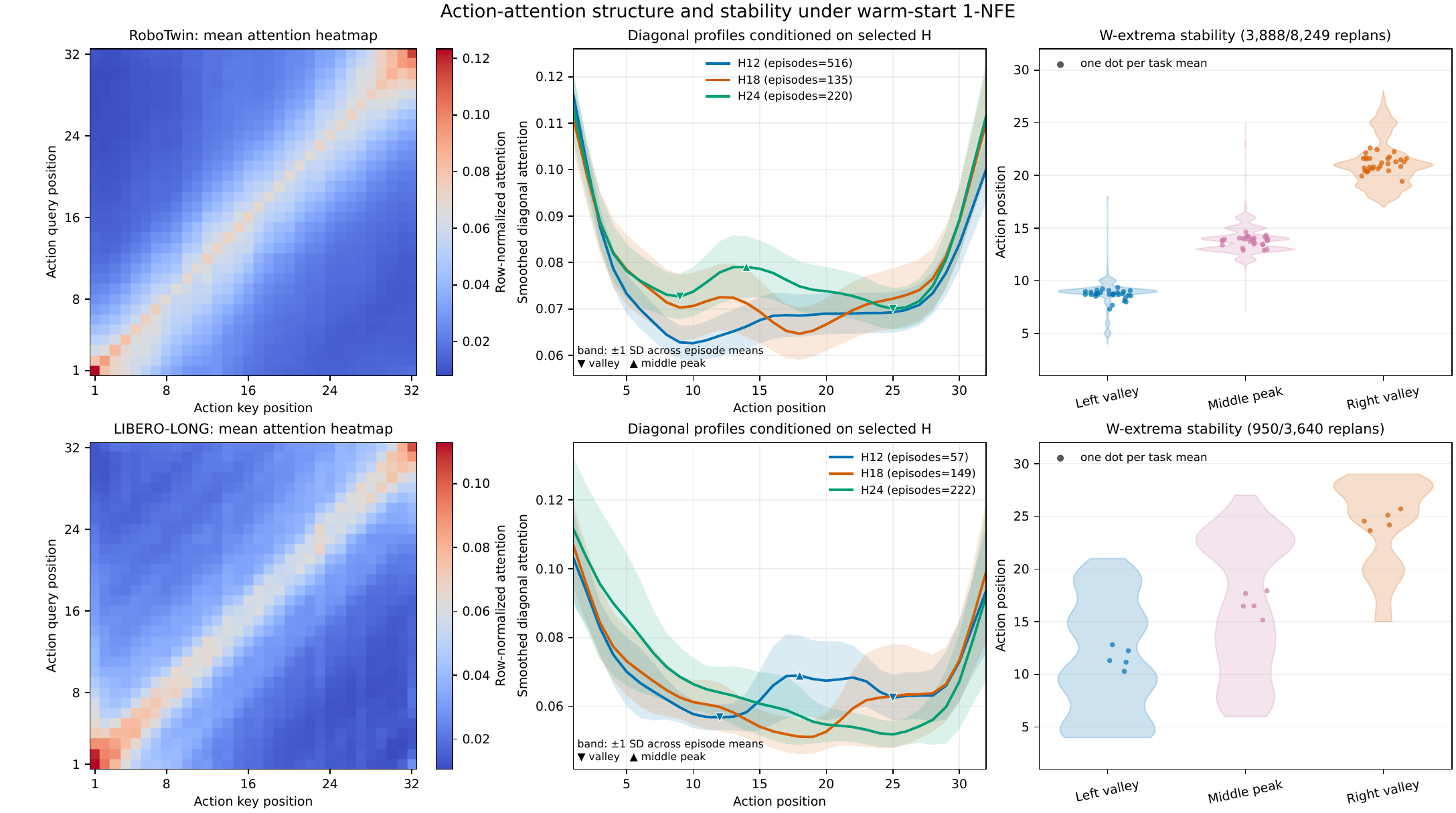}
    \caption{Attention stability across RoboTwin (top) and LIBERO-Long
    (bottom). From left to right: episode-balanced mean action-attention,
    diagonal profiles conditioned on the online selected horizon (bands show
    one standard deviation across episode means), and task-level locations of
    detected W extrema. Only warm-start 1-NFE replans are included; bootstrap
    plans are excluded.}
    \label{fig:attention-stability}
\end{figure}

This appendix provides additional measurements underlying
\zcref{fig:w-attention,fig:attention-stability}. Across replanning rounds, the
effective execution horizon changes and the diagonal profiles often retain
elevated endpoint anchors together with state-dependent interior structure.
The prevalence and location of the two-valley structure vary across tasks,
especially on LIBERO-Long. This variation motivates online boundary selection
instead of a fixed global attention template.\looseness=-1

\begin{figure}[H]
    \centering
    \includegraphics[width=0.62\textwidth,trim=0 10 0 0,clip]{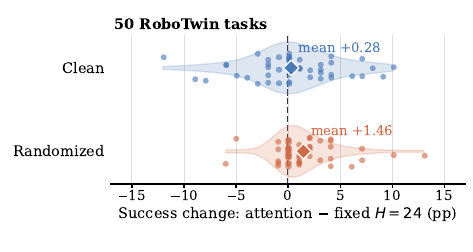}
    \vspace{-0.45\baselineskip}
    \caption{Per-task success change of attention replanning over fixed
    $H=24$; diamonds show means.}
    \label{fig:taskwise-gain}
\end{figure}

\noindent\textbf{Task-wise robustness.}
Across all 50 RoboTwin tasks, attention-guided replanning improves over fixed
$H=24$ by 0.28 points on clean evaluations and 1.46 points under randomization.
The task-level spread in \zcref{fig:taskwise-gain} shows a larger aggregate
gain under distribution shift, although individual tasks remain heterogeneous.
Thus attention improves the aggregate result without hiding task-level
variation.

For the matched fixed-$H=18$ comparison, 2,738 episodes share identical accepted
environment seeds with attention-guided inference. Attention improves success by
0.88 points on this subset; a task-cluster bootstrap gives a 95\% confidence
interval of $[-1.41,2.40]$ points, indicating comparable task-level performance
while selecting the execution horizon online.

Among warm-start replans, an exact two-valley W is detected in 3,888/8,249
RoboTwin replans (47.1\%) and 950/3,640 LIBERO-Long replans (26.1\%). RoboTwin
extrema are comparatively concentrated ($8.83\!\pm\!1.29$,
$13.86\!\pm\!1.27$, and $21.10\!\pm\!2.17$ for the left valley, middle peak,
and right valley), whereas LIBERO-Long exhibits broader variation. Thus, the W
is a recurring, state-dependent cue. The horizon-conditioned curves group
online replans by their selected $H$ and characterize the resulting attention
structure across both benchmarks. For this descriptive statistic, we smooth
each row-normalized attention diagonal with a Gaussian kernel of standard
deviation 1.2 and require exactly two valleys at action positions 4--29, each
with prominence at least 10\% of the within-profile range and separated by at
least four positions; the intervening maximum defines the middle peak.

\begin{figure}[H]
    \centering
    \includegraphics[width=\textwidth]{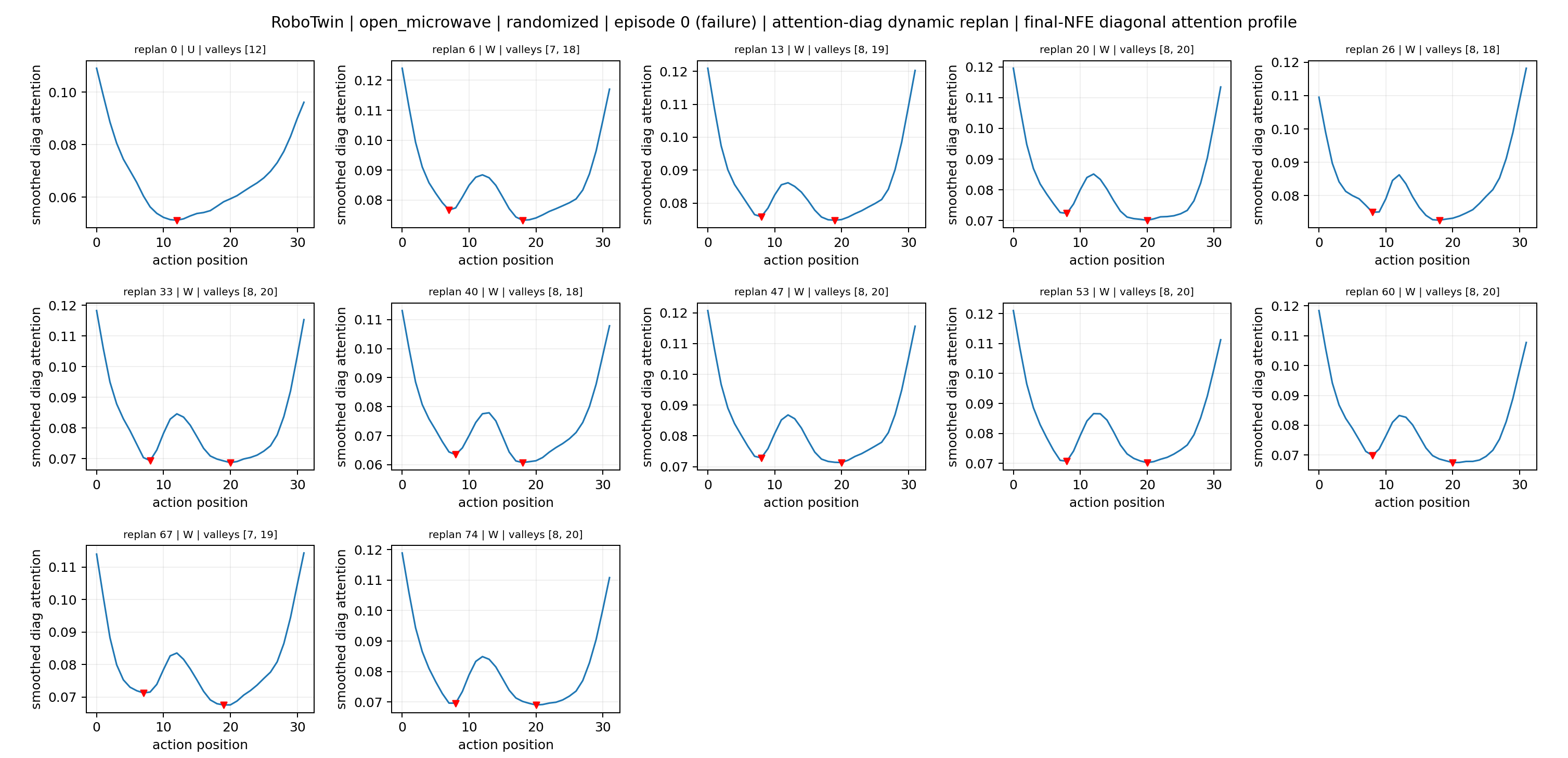}
    \caption{Diagonal action-attention profiles across replanning rounds on
    RoboTwin \texttt{open\_microwave}. The effective horizon varies across the
    episode, while several rounds exhibit the W-like high--low--high--low--high
    profile. Red markers identify its two valleys.}
    \label{fig:appendix-robotwin-w}
\end{figure}

\begin{figure}[H]
    \centering
    \includegraphics[width=\textwidth]{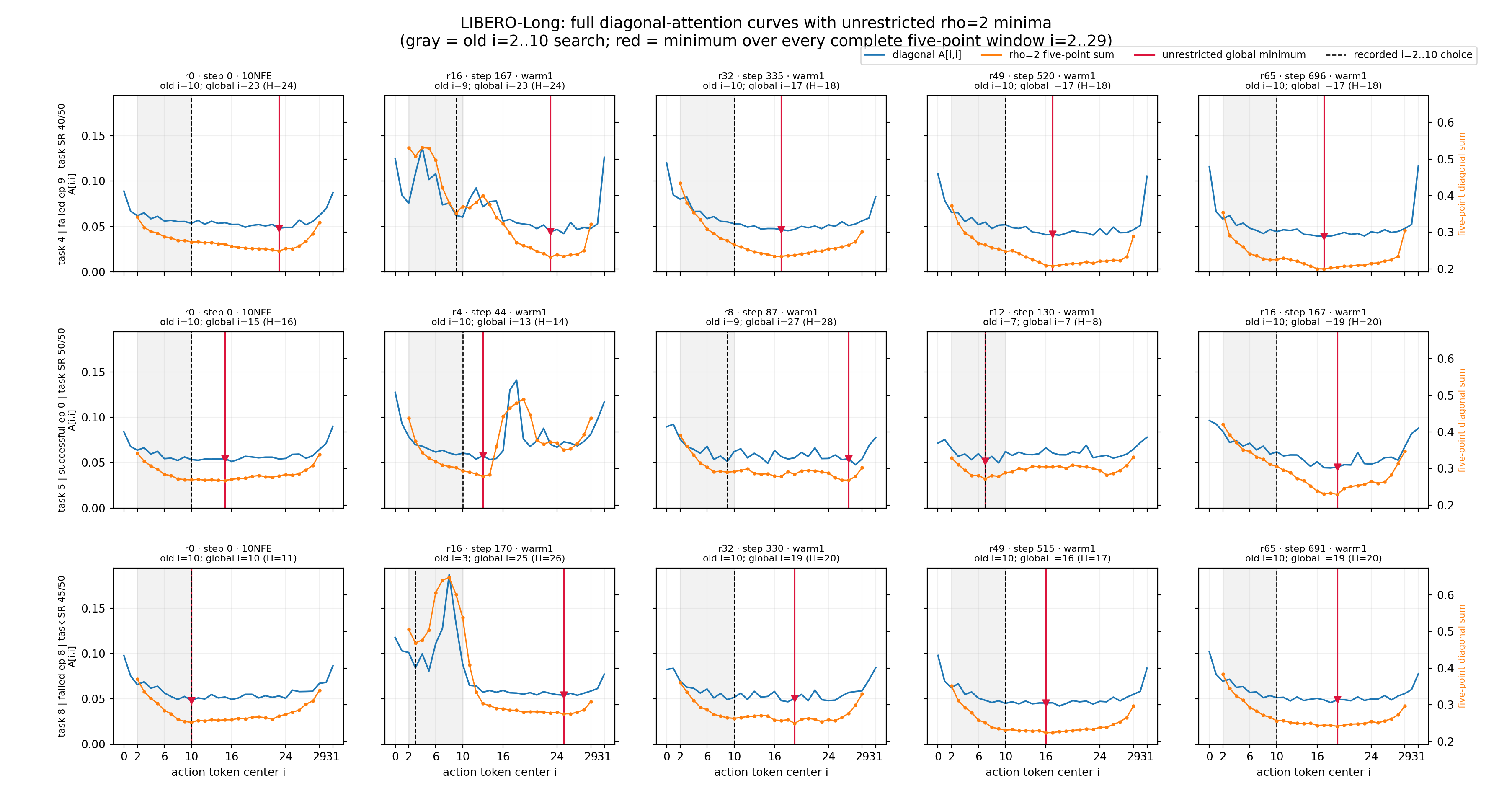}
    \caption{Additional full-range diagonal-attention traces from distinct
    LIBERO-Long tasks and replanning horizons. Endpoint elevation recurs across
    tasks; state-dependent interior structure determines whether and where a
    second valley emerges. This variation motivates restricted, online search
    rather than a globally fixed attention threshold shared across tasks.}
    \label{fig:appendix-libero-attention}
\end{figure}

\begin{figure*}[t]
    \centering
    \includegraphics[width=0.98\textwidth]{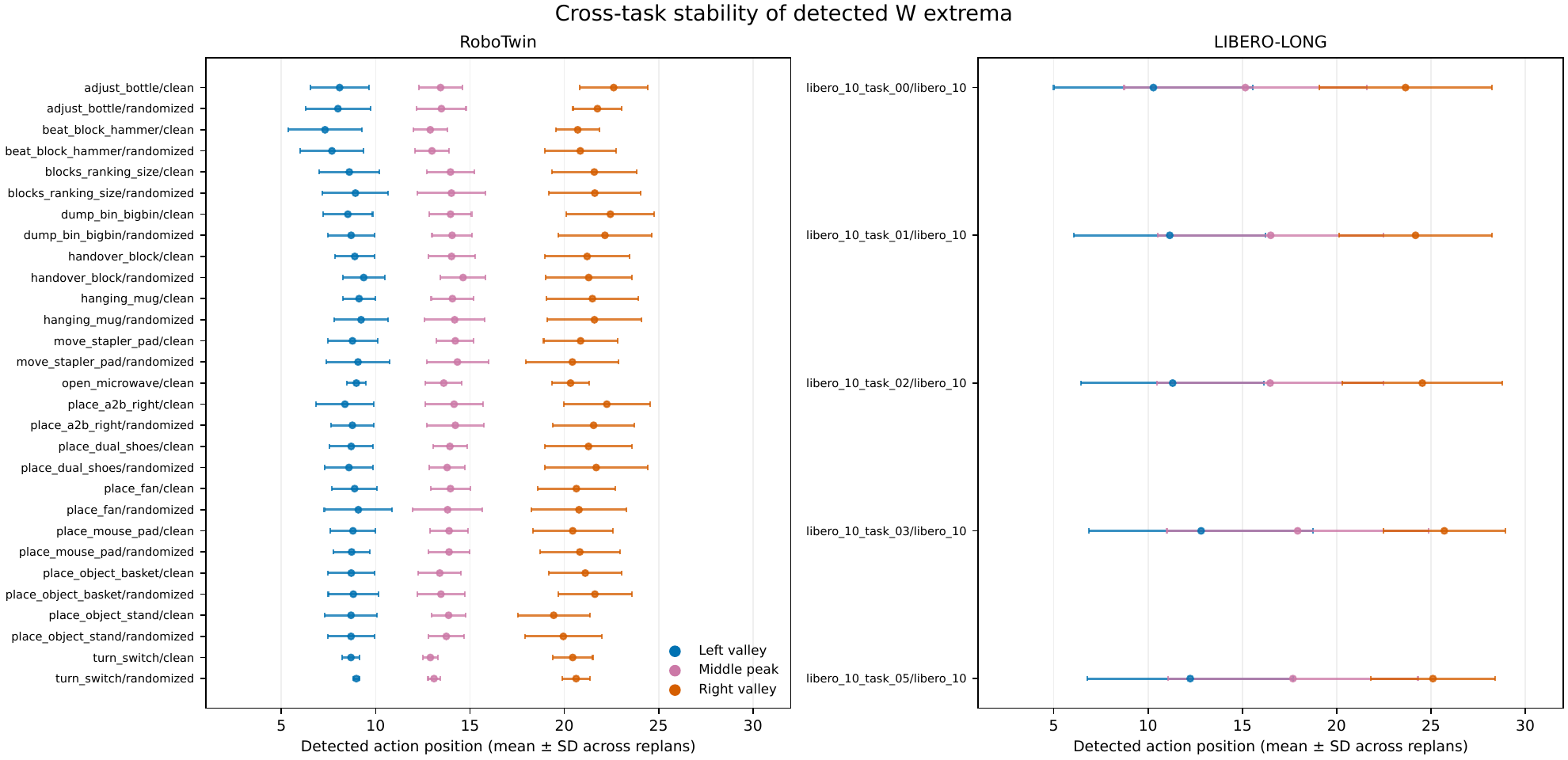}
    \caption{Cross-task stability of detected W extrema. Points and error bars
    show the mean and standard deviation across warm-start replans within each
    task--condition cell. RoboTwin exhibits more concentrated extrema, whereas
    LIBERO-Long shows substantially greater task-dependent variation.}
    \label{fig:appendix-attention-extrema}
\end{figure*}
\clearpage

\section{Complete Per-Task RoboTwin Comparison}
\label{app:robotwin-per-task}

\zcref{tab:robotwin-per-task} reports all 50 RoboTwin tasks under clean (C) and
randomized (R) evaluation. Published comparison results are taken from FastWAM
\citep{yuan2026fastwam}; our attention-guided results contain 100 episodes per
task and condition. The resulting averages are 91.48\% under clean conditions,
91.06\% under randomization, and 91.27\% overall.\looseness=-1

\begin{table}[H]
\centering
\tiny
\renewcommand{\arraystretch}{0.92}
\setlength{\tabcolsep}{1.2pt}
\resizebox{\textwidth}{!}{%
\begin{tabular}{l*{8}{cc}}
\toprule
& \multicolumn{2}{c}{\textbf{Ours}} & \multicolumn{2}{c}{FastWAM}
& \multicolumn{2}{c}{Joint} & \multicolumn{2}{c}{IDM}
& \multicolumn{2}{c}{No co-train} & \multicolumn{2}{c}{LingBot-VA}
& \multicolumn{2}{c}{$\pi_{0.5}$} & \multicolumn{2}{c}{Motus}\\
\cmidrule(lr){2-3}\cmidrule(lr){4-5}\cmidrule(lr){6-7}\cmidrule(lr){8-9}
\cmidrule(lr){10-11}\cmidrule(lr){12-13}\cmidrule(lr){14-15}\cmidrule(lr){16-17}
Task & C & R & C & R & C & R & C & R & C & R & C & R & C & R & C & R\\
\midrule
Adjust Bottle & 100\relneutralcompact{$0$} & 100\relneutralcompact{$0$} & 100 & 100 & 98\rellosscompact{$-2$} & 99\rellosscompact{$-1$} & 94\rellosscompact{$-6$} & 99\rellosscompact{$-1$} & 98\rellosscompact{$-2$} & 100\relneutralcompact{$0$} & 90\rellosscompact{$-10$} & 94\rellosscompact{$-6$} & 100\relneutralcompact{$0$} & 99\rellosscompact{$-1$} & 89\rellosscompact{$-11$} & 93\rellosscompact{$-7$}\\
Beat Block Hammer & 100\relgaincompact{$+1$} & 98\relgaincompact{$+1$} & 99 & 97 & 100\relgaincompact{$+1$} & 98\relgaincompact{$+1$} & 98\rellosscompact{$-1$} & 98\relgaincompact{$+1$} & 80\rellosscompact{$-19$} & 92\rellosscompact{$-5$} & 96\rellosscompact{$-3$} & 98\relgaincompact{$+1$} & 96\rellosscompact{$-3$} & 93\rellosscompact{$-4$} & 95\rellosscompact{$-4$} & 88\rellosscompact{$-9$}\\
Blocks Ranking RGB & 100\relneutralcompact{$0$} & 97\rellosscompact{$-3$} & 100 & 100 & 100\relneutralcompact{$0$} & 100\relneutralcompact{$0$} & 100\relneutralcompact{$0$} & 99\rellosscompact{$-1$} & 88\rellosscompact{$-12$} & 86\rellosscompact{$-14$} & 99\rellosscompact{$-1$} & 98\rellosscompact{$-2$} & 92\rellosscompact{$-8$} & 85\rellosscompact{$-15$} & 99\rellosscompact{$-1$} & 97\rellosscompact{$-3$}\\
Blocks Ranking Size & 97\relgaincompact{$+3$} & 89\rellosscompact{$-9$} & 94 & 98 & 83\rellosscompact{$-11$} & 91\rellosscompact{$-7$} & 79\rellosscompact{$-15$} & 90\rellosscompact{$-8$} & 56\rellosscompact{$-38$} & 62\rellosscompact{$-36$} & 94\relneutralcompact{$0$} & 96\rellosscompact{$-2$} & 49\rellosscompact{$-45$} & 26\rellosscompact{$-72$} & 75\rellosscompact{$-19$} & 63\rellosscompact{$-35$}\\
Click Alarmclock & 100\relneutralcompact{$0$} & 100\relneutralcompact{$0$} & 100 & 100 & 100\relneutralcompact{$0$} & 100\relneutralcompact{$0$} & 98\rellosscompact{$-2$} & 100\relneutralcompact{$0$} & 100\relneutralcompact{$0$} & 98\rellosscompact{$-2$} & 99\rellosscompact{$-1$} & 100\relneutralcompact{$0$} & 98\rellosscompact{$-2$} & 89\rellosscompact{$-11$} & 100\relneutralcompact{$0$} & 100\relneutralcompact{$0$}\\
Click Bell & 100\relneutralcompact{$0$} & 99\rellosscompact{$-1$} & 100 & 100 & 100\relneutralcompact{$0$} & 98\rellosscompact{$-2$} & 100\relneutralcompact{$0$} & 96\rellosscompact{$-4$} & 100\relneutralcompact{$0$} & 100\relneutralcompact{$0$} & 100\relneutralcompact{$0$} & 100\relneutralcompact{$0$} & 99\rellosscompact{$-1$} & 66\rellosscompact{$-34$} & 100\relneutralcompact{$0$} & 100\relneutralcompact{$0$}\\
Dump Bin Bigbin & 95\rellosscompact{$-2$} & 93\rellosscompact{$-3$} & 97 & 96 & 95\rellosscompact{$-2$} & 95\rellosscompact{$-1$} & 93\rellosscompact{$-4$} & 98\relgaincompact{$+2$} & 92\rellosscompact{$-5$} & 94\rellosscompact{$-2$} & 89\rellosscompact{$-8$} & 96\relneutralcompact{$0$} & 92\rellosscompact{$-5$} & 97\relgaincompact{$+1$} & 95\rellosscompact{$-2$} & 91\rellosscompact{$-5$}\\
Grab Roller & 100\relneutralcompact{$0$} & 100\relneutralcompact{$0$} & 100 & 100 & 100\relneutralcompact{$0$} & 100\relneutralcompact{$0$} & 100\relneutralcompact{$0$} & 100\relneutralcompact{$0$} & 100\relneutralcompact{$0$} & 100\relneutralcompact{$0$} & 100\relneutralcompact{$0$} & 100\relneutralcompact{$0$} & 100\relneutralcompact{$0$} & 100\relneutralcompact{$0$} & 100\relneutralcompact{$0$} & 100\relneutralcompact{$0$}\\
Handover Block & 94\rellosscompact{$-1$} & 82\relgaincompact{$+1$} & 95 & 81 & 93\rellosscompact{$-2$} & 91\relgaincompact{$+10$} & 97\relgaincompact{$+2$} & 94\relgaincompact{$+13$} & 58\rellosscompact{$-37$} & 46\rellosscompact{$-35$} & 99\relgaincompact{$+4$} & 78\rellosscompact{$-3$} & 66\rellosscompact{$-29$} & 57\rellosscompact{$-24$} & 86\rellosscompact{$-9$} & 73\rellosscompact{$-8$}\\
Handover Mic & 99\relneutralcompact{$0$} & 97\rellosscompact{$-3$} & 99 & 100 & 100\relgaincompact{$+1$} & 100\relneutralcompact{$0$} & 98\rellosscompact{$-1$} & 99\rellosscompact{$-1$} & 100\relgaincompact{$+1$} & 100\relneutralcompact{$0$} & 94\rellosscompact{$-5$} & 96\rellosscompact{$-4$} & 98\rellosscompact{$-1$} & 97\rellosscompact{$-3$} & 78\rellosscompact{$-21$} & 63\rellosscompact{$-37$}\\
Hanging Mug & 69\relgaincompact{$+11$} & 74\relgaincompact{$+12$} & 58 & 62 & 71\relgaincompact{$+13$} & 56\rellosscompact{$-6$} & 66\relgaincompact{$+8$} & 62\relneutralcompact{$0$} & 28\rellosscompact{$-30$} & 40\rellosscompact{$-22$} & 40\rellosscompact{$-18$} & 28\rellosscompact{$-34$} & 18\rellosscompact{$-40$} & 17\rellosscompact{$-45$} & 38\rellosscompact{$-20$} & 38\rellosscompact{$-24$}\\
Lift Pot & 98\rellosscompact{$-2$} & 100\relneutralcompact{$0$} & 100 & 100 & 100\relneutralcompact{$0$} & 100\relneutralcompact{$0$} & 100\relneutralcompact{$0$} & 100\relneutralcompact{$0$} & 92\rellosscompact{$-8$} & 90\rellosscompact{$-10$} & 100\relneutralcompact{$0$} & 99\rellosscompact{$-1$} & 96\rellosscompact{$-4$} & 85\rellosscompact{$-15$} & 96\rellosscompact{$-4$} & 99\rellosscompact{$-1$}\\
Move Can Pot & 94\relgaincompact{$+4$} & 93\relgaincompact{$+5$} & 90 & 88 & 97\relgaincompact{$+7$} & 99\relgaincompact{$+11$} & 97\relgaincompact{$+7$} & 100\relgaincompact{$+12$} & 80\rellosscompact{$-10$} & 68\rellosscompact{$-20$} & 94\relgaincompact{$+4$} & 97\relgaincompact{$+9$} & 51\rellosscompact{$-39$} & 55\rellosscompact{$-33$} & 34\rellosscompact{$-56$} & 74\rellosscompact{$-14$}\\
Move Pillbottle Pad & 100\relneutralcompact{$0$} & 99\relneutralcompact{$0$} & 100 & 99 & 99\rellosscompact{$-1$} & 100\relgaincompact{$+1$} & 98\rellosscompact{$-2$} & 100\relgaincompact{$+1$} & 88\rellosscompact{$-12$} & 96\rellosscompact{$-3$} & 99\rellosscompact{$-1$} & 99\relneutralcompact{$0$} & 84\rellosscompact{$-16$} & 61\rellosscompact{$-38$} & 93\rellosscompact{$-7$} & 96\rellosscompact{$-3$}\\
Move Playingcard Away & 100\relneutralcompact{$0$} & 100\relneutralcompact{$0$} & 100 & 100 & 100\relneutralcompact{$0$} & 100\relneutralcompact{$0$} & 99\rellosscompact{$-1$} & 100\relneutralcompact{$0$} & 94\rellosscompact{$-6$} & 96\rellosscompact{$-4$} & 100\relneutralcompact{$0$} & 99\rellosscompact{$-1$} & 96\rellosscompact{$-4$} & 84\rellosscompact{$-16$} & 100\relneutralcompact{$0$} & 96\rellosscompact{$-4$}\\
Move Stapler Pad & 68\rellosscompact{$-9$} & 63\rellosscompact{$-1$} & 77 & 64 & 85\relgaincompact{$+8$} & 81\relgaincompact{$+17$} & 89\relgaincompact{$+12$} & 85\relgaincompact{$+21$} & 64\rellosscompact{$-13$} & 78\relgaincompact{$+14$} & 91\relgaincompact{$+14$} & 79\relgaincompact{$+15$} & 56\rellosscompact{$-21$} & 42\rellosscompact{$-22$} & 83\relgaincompact{$+6$} & 85\relgaincompact{$+21$}\\
Open Laptop & 96\rellosscompact{$-2$} & 100\relneutralcompact{$0$} & 98 & 100 & 89\rellosscompact{$-9$} & 92\rellosscompact{$-8$} & 92\rellosscompact{$-6$} & 92\rellosscompact{$-8$} & 100\relgaincompact{$+2$} & 98\rellosscompact{$-2$} & 92\rellosscompact{$-6$} & 94\rellosscompact{$-6$} & 90\rellosscompact{$-8$} & 96\rellosscompact{$-4$} & 95\rellosscompact{$-3$} & 91\rellosscompact{$-9$}\\
Open Microwave & 70\relgaincompact{$+8$} & \textbf{51\relgaincompact{$+6$}} & 62 & 45 & 3\rellosscompact{$-59$} & 14\rellosscompact{$-31$} & 54\rellosscompact{$-8$} & 53\relgaincompact{$+8$} & 46\rellosscompact{$-16$} & 52\relgaincompact{$+7$} & 82\relgaincompact{$+20$} & 86\relgaincompact{$+41$} & 34\rellosscompact{$-28$} & 77\relgaincompact{$+32$} & 95\relgaincompact{$+33$} & 91\relgaincompact{$+46$}\\
Pick Diverse Bottles & 77\rellosscompact{$-3$} & 86\relgaincompact{$+1$} & 80 & 85 & 86\relgaincompact{$+6$} & 87\relgaincompact{$+2$} & 87\relgaincompact{$+7$} & 89\relgaincompact{$+4$} & 58\rellosscompact{$-22$} & 62\rellosscompact{$-23$} & 89\relgaincompact{$+9$} & 82\rellosscompact{$-3$} & 81\relgaincompact{$+1$} & 71\rellosscompact{$-14$} & 90\relgaincompact{$+10$} & 91\relgaincompact{$+6$}\\
Pick Dual Bottles & 99\rellosscompact{$-1$} & 96\relneutralcompact{$0$} & 100 & 96 & 98\rellosscompact{$-2$} & 99\relgaincompact{$+3$} & 100\relneutralcompact{$0$} & 98\relgaincompact{$+2$} & 80\rellosscompact{$-20$} & 74\rellosscompact{$-22$} & 100\relneutralcompact{$0$} & 99\relgaincompact{$+3$} & 93\rellosscompact{$-7$} & 63\rellosscompact{$-33$} & 96\rellosscompact{$-4$} & 90\rellosscompact{$-6$}\\
Place A2B Left & 97\relgaincompact{$+2$} & 96\relgaincompact{$+3$} & 95 & 93 & 96\relgaincompact{$+1$} & 96\relgaincompact{$+3$} & 97\relgaincompact{$+2$} & 96\relgaincompact{$+3$} & 84\rellosscompact{$-11$} & 92\rellosscompact{$-1$} & 97\relgaincompact{$+2$} & 93\relneutralcompact{$0$} & 87\rellosscompact{$-8$} & 82\rellosscompact{$-11$} & 88\rellosscompact{$-7$} & 79\rellosscompact{$-14$}\\
Place A2B Right & 99\relgaincompact{$+6$} & 95\rellosscompact{$-4$} & 93 & 99 & 95\relgaincompact{$+2$} & 95\rellosscompact{$-4$} & 94\relgaincompact{$+1$} & 98\rellosscompact{$-1$} & 88\rellosscompact{$-5$} & 84\rellosscompact{$-15$} & 97\relgaincompact{$+4$} & 95\rellosscompact{$-4$} & 87\rellosscompact{$-6$} & 84\rellosscompact{$-15$} & 91\rellosscompact{$-2$} & 87\rellosscompact{$-12$}\\
Place Bread Basket & 87\rellosscompact{$-4$} & 97\relgaincompact{$+4$} & 91 & 93 & 89\rellosscompact{$-2$} & 94\relgaincompact{$+1$} & 91\relneutralcompact{$0$} & 97\relgaincompact{$+4$} & 74\rellosscompact{$-17$} & 76\rellosscompact{$-17$} & 97\relgaincompact{$+6$} & 95\relgaincompact{$+2$} & 77\rellosscompact{$-14$} & 64\rellosscompact{$-29$} & 91\relneutralcompact{$0$} & 94\relgaincompact{$+1$}\\
Place Bread Skillet & 91\relgaincompact{$+1$} & 91\rellosscompact{$-2$} & 90 & 93 & 90\relneutralcompact{$0$} & 93\relneutralcompact{$0$} & 90\relneutralcompact{$0$} & 95\relgaincompact{$+2$} & 98\relgaincompact{$+8$} & 84\rellosscompact{$-9$} & 95\relgaincompact{$+5$} & 90\rellosscompact{$-3$} & 85\rellosscompact{$-5$} & 66\rellosscompact{$-27$} & 86\rellosscompact{$-4$} & 83\rellosscompact{$-10$}\\
Place Burger Fries & 93\rellosscompact{$-3$} & 99\relneutralcompact{$0$} & 96 & 99 & 100\relgaincompact{$+4$} & 100\relgaincompact{$+1$} & 97\relgaincompact{$+1$} & 99\relneutralcompact{$0$} & 94\rellosscompact{$-2$} & 96\rellosscompact{$-3$} & 97\relgaincompact{$+1$} & 95\rellosscompact{$-4$} & 94\rellosscompact{$-2$} & 87\rellosscompact{$-12$} & 98\relgaincompact{$+2$} & 98\rellosscompact{$-1$}\\
Place Can Basket & 68\rellosscompact{$-3$} & 54\rellosscompact{$-15$} & 71 & 69 & 50\rellosscompact{$-21$} & 23\rellosscompact{$-46$} & 37\rellosscompact{$-34$} & 28\rellosscompact{$-41$} & 72\relgaincompact{$+1$} & 72\relgaincompact{$+3$} & 81\relgaincompact{$+10$} & 84\relgaincompact{$+15$} & 62\rellosscompact{$-9$} & 62\rellosscompact{$-7$} & 81\relgaincompact{$+10$} & 76\relgaincompact{$+7$}\\
Place Cans Plasticbox & 99\relneutralcompact{$0$} & 94\rellosscompact{$-2$} & 99 & 96 & 98\rellosscompact{$-1$} & 98\relgaincompact{$+2$} & 98\rellosscompact{$-1$} & 96\relneutralcompact{$0$} & 98\rellosscompact{$-1$} & 96\relneutralcompact{$0$} & 100\relgaincompact{$+1$} & 99\relgaincompact{$+3$} & 94\rellosscompact{$-5$} & 84\rellosscompact{$-12$} & 98\rellosscompact{$-1$} & 94\rellosscompact{$-2$}\\
Place Container Plate & 99\relgaincompact{$+3$} & 99\rellosscompact{$-1$} & 96 & 100 & 99\relgaincompact{$+3$} & 98\rellosscompact{$-2$} & 100\relgaincompact{$+4$} & 96\rellosscompact{$-4$} & 94\rellosscompact{$-2$} & 98\rellosscompact{$-2$} & 99\relgaincompact{$+3$} & 97\rellosscompact{$-3$} & 99\relgaincompact{$+3$} & 95\rellosscompact{$-5$} & 98\relgaincompact{$+2$} & 99\rellosscompact{$-1$}\\
Place Dual Shoes & 89\rellosscompact{$-5$} & 88\relneutralcompact{$0$} & 94 & 88 & 93\rellosscompact{$-1$} & 89\relgaincompact{$+1$} & 85\rellosscompact{$-9$} & 87\rellosscompact{$-1$} & 80\rellosscompact{$-14$} & 74\rellosscompact{$-14$} & 94\relneutralcompact{$0$} & 89\relgaincompact{$+1$} & 75\rellosscompact{$-19$} & 75\rellosscompact{$-13$} & 93\rellosscompact{$-1$} & 87\rellosscompact{$-1$}\\
Place Empty Cup & 100\relneutralcompact{$0$} & 100\relneutralcompact{$0$} & 100 & 100 & 100\relneutralcompact{$0$} & 100\relneutralcompact{$0$} & 100\relneutralcompact{$0$} & 100\relneutralcompact{$0$} & 100\relneutralcompact{$0$} & 100\relneutralcompact{$0$} & 100\relneutralcompact{$0$} & 100\relneutralcompact{$0$} & 100\relneutralcompact{$0$} & 99\rellosscompact{$-1$} & 99\rellosscompact{$-1$} & 98\rellosscompact{$-2$}\\
Place Fan & 96\relneutralcompact{$0$} & 93\rellosscompact{$-3$} & 96 & 96 & 99\relgaincompact{$+3$} & 96\relneutralcompact{$0$} & 97\relgaincompact{$+1$} & 95\rellosscompact{$-1$} & 80\rellosscompact{$-16$} & 88\rellosscompact{$-8$} & 99\relgaincompact{$+3$} & 93\rellosscompact{$-3$} & 87\rellosscompact{$-9$} & 85\rellosscompact{$-11$} & 91\rellosscompact{$-5$} & 87\rellosscompact{$-9$}\\
Place Mouse Pad & 88\relgaincompact{$+5$} & 84\rellosscompact{$-5$} & 83 & 89 & 96\relgaincompact{$+13$} & 91\relgaincompact{$+2$} & 97\relgaincompact{$+14$} & 93\relgaincompact{$+4$} & 64\rellosscompact{$-19$} & 76\rellosscompact{$-13$} & 93\relgaincompact{$+10$} & 96\relgaincompact{$+7$} & 60\rellosscompact{$-23$} & 39\rellosscompact{$-50$} & 66\rellosscompact{$-17$} & 68\rellosscompact{$-21$}\\
Place Object Basket & 81\rellosscompact{$-8$} & 80\rellosscompact{$-8$} & 89 & 88 & 86\rellosscompact{$-3$} & 81\rellosscompact{$-7$} & 87\rellosscompact{$-2$} & 82\rellosscompact{$-6$} & 82\rellosscompact{$-7$} & 90\relgaincompact{$+2$} & 91\relgaincompact{$+2$} & 88\relneutralcompact{$0$} & 80\rellosscompact{$-9$} & 76\rellosscompact{$-12$} & 81\rellosscompact{$-8$} & 87\rellosscompact{$-1$}\\
Place Object Scale & 96\relgaincompact{$+6$} & 94\rellosscompact{$-3$} & 90 & 97 & 96\relgaincompact{$+6$} & 99\relgaincompact{$+2$} & 99\relgaincompact{$+9$} & 99\relgaincompact{$+2$} & 86\rellosscompact{$-4$} & 80\rellosscompact{$-17$} & 96\relgaincompact{$+6$} & 95\rellosscompact{$-2$} & 86\rellosscompact{$-4$} & 80\rellosscompact{$-17$} & 88\rellosscompact{$-2$} & 85\rellosscompact{$-12$}\\
Place Object Stand & 95\relgaincompact{$+5$} & 93\rellosscompact{$-1$} & 90 & 94 & 92\relgaincompact{$+2$} & 98\relgaincompact{$+4$} & 96\relgaincompact{$+6$} & 100\relgaincompact{$+6$} & 82\rellosscompact{$-8$} & 92\rellosscompact{$-2$} & 99\relgaincompact{$+9$} & 96\relgaincompact{$+2$} & 91\relgaincompact{$+1$} & 85\rellosscompact{$-9$} & 98\relgaincompact{$+8$} & 97\relgaincompact{$+3$}\\
Place Phone Stand & 95\rellosscompact{$-2$} & 99\relneutralcompact{$0$} & 97 & 99 & 100\relgaincompact{$+3$} & 100\relgaincompact{$+1$} & 99\relgaincompact{$+2$} & 99\relneutralcompact{$0$} & 90\rellosscompact{$-7$} & 92\rellosscompact{$-7$} & 97\relneutralcompact{$0$} & 97\rellosscompact{$-2$} & 81\rellosscompact{$-16$} & 81\rellosscompact{$-18$} & 87\rellosscompact{$-10$} & 86\rellosscompact{$-13$}\\
Place Shoe & 95\rellosscompact{$-1$} & 98\rellosscompact{$-1$} & 96 & 99 & 95\rellosscompact{$-1$} & 97\rellosscompact{$-2$} & 95\rellosscompact{$-1$} & 98\rellosscompact{$-1$} & 92\rellosscompact{$-4$} & 90\rellosscompact{$-9$} & 98\relgaincompact{$+2$} & 98\rellosscompact{$-1$} & 92\rellosscompact{$-4$} & 93\rellosscompact{$-6$} & 99\relgaincompact{$+3$} & 97\rellosscompact{$-2$}\\
Press Stapler & 94\relgaincompact{$+4$} & 96\rellosscompact{$-1$} & 90 & 97 & 52\rellosscompact{$-38$} & 50\rellosscompact{$-47$} & 50\rellosscompact{$-40$} & 57\rellosscompact{$-40$} & 80\rellosscompact{$-10$} & 80\rellosscompact{$-17$} & 85\rellosscompact{$-5$} & 82\rellosscompact{$-15$} & 87\rellosscompact{$-3$} & 83\rellosscompact{$-14$} & 93\relgaincompact{$+3$} & 98\relgaincompact{$+1$}\\
Put Bottles Dustbin & 91\rellosscompact{$-4$} & 91\relgaincompact{$+1$} & 95 & 90 & 93\rellosscompact{$-2$} & 95\relgaincompact{$+5$} & 97\relgaincompact{$+2$} & 92\relgaincompact{$+2$} & 78\rellosscompact{$-17$} & 88\rellosscompact{$-2$} & 87\rellosscompact{$-8$} & 91\relgaincompact{$+1$} & 84\rellosscompact{$-11$} & 79\rellosscompact{$-11$} & 81\rellosscompact{$-14$} & 79\rellosscompact{$-11$}\\
Put Object Cabinet & 84\rellosscompact{$-10$} & 87\rellosscompact{$-2$} & 94 & 89 & 95\relgaincompact{$+1$} & 90\relgaincompact{$+1$} & 93\rellosscompact{$-1$} & 90\relgaincompact{$+1$} & 88\rellosscompact{$-6$} & 84\rellosscompact{$-5$} & 85\rellosscompact{$-9$} & 87\rellosscompact{$-2$} & 80\rellosscompact{$-14$} & 79\rellosscompact{$-10$} & 88\rellosscompact{$-6$} & 71\rellosscompact{$-18$}\\
Rotate QRcode & 86\rellosscompact{$-7$} & 88\rellosscompact{$-1$} & 93 & 89 & 91\rellosscompact{$-2$} & 92\relgaincompact{$+3$} & 91\rellosscompact{$-2$} & 86\rellosscompact{$-3$} & 82\rellosscompact{$-11$} & 78\rellosscompact{$-11$} & 96\relgaincompact{$+3$} & 91\relgaincompact{$+2$} & 89\rellosscompact{$-4$} & 87\rellosscompact{$-2$} & 89\rellosscompact{$-4$} & 73\rellosscompact{$-16$}\\
Scan Object & 90\relgaincompact{$+1$} & 91\rellosscompact{$-1$} & 89 & 92 & 92\relgaincompact{$+3$} & 92\relneutralcompact{$0$} & 93\relgaincompact{$+4$} & 90\rellosscompact{$-2$} & 78\rellosscompact{$-11$} & 86\rellosscompact{$-6$} & 96\relgaincompact{$+7$} & 91\rellosscompact{$-1$} & 72\rellosscompact{$-17$} & 65\rellosscompact{$-27$} & 67\rellosscompact{$-22$} & 66\rellosscompact{$-26$}\\
Shake Bottle & 100\relneutralcompact{$0$} & 100\relneutralcompact{$0$} & 100 & 100 & 100\relneutralcompact{$0$} & 100\relneutralcompact{$0$} & 100\relneutralcompact{$0$} & 100\relneutralcompact{$0$} & 100\relneutralcompact{$0$} & 100\relneutralcompact{$0$} & 100\relneutralcompact{$0$} & 97\rellosscompact{$-3$} & 99\rellosscompact{$-1$} & 97\rellosscompact{$-3$} & 100\relneutralcompact{$0$} & 97\rellosscompact{$-3$}\\
Shake Bottle Horizontally & 100\relneutralcompact{$0$} & 100\relneutralcompact{$0$} & 100 & 100 & 100\relneutralcompact{$0$} & 100\relneutralcompact{$0$} & 100\relneutralcompact{$0$} & 100\relneutralcompact{$0$} & 100\relneutralcompact{$0$} & 100\relneutralcompact{$0$} & 100\relneutralcompact{$0$} & 99\rellosscompact{$-1$} & 99\rellosscompact{$-1$} & 99\rellosscompact{$-1$} & 100\relneutralcompact{$0$} & 98\rellosscompact{$-2$}\\
Stack Blocks Three & 96\relgaincompact{$+1$} & 95\rellosscompact{$-2$} & 95 & 97 & 98\relgaincompact{$+3$} & 97\relneutralcompact{$0$} & 99\relgaincompact{$+4$} & 95\rellosscompact{$-2$} & 90\rellosscompact{$-5$} & 90\rellosscompact{$-7$} & 99\relgaincompact{$+4$} & 98\relgaincompact{$+1$} & 91\rellosscompact{$-4$} & 76\rellosscompact{$-21$} & 91\rellosscompact{$-4$} & 95\rellosscompact{$-2$}\\
Stack Blocks Two & 100\relneutralcompact{$0$} & 100\relneutralcompact{$0$} & 100 & 100 & 100\relneutralcompact{$0$} & 100\relneutralcompact{$0$} & 100\relneutralcompact{$0$} & 100\relneutralcompact{$0$} & 100\relneutralcompact{$0$} & 98\rellosscompact{$-2$} & 100\relneutralcompact{$0$} & 98\rellosscompact{$-2$} & 97\rellosscompact{$-3$} & 100\relneutralcompact{$0$} & 100\relneutralcompact{$0$} & 98\rellosscompact{$-2$}\\
Stack Bowls Three & 72\rellosscompact{$-8$} & 82\relgaincompact{$+1$} & 80 & 81 & 84\relgaincompact{$+4$} & 86\relgaincompact{$+5$} & 85\relgaincompact{$+5$} & 83\relgaincompact{$+2$} & 66\rellosscompact{$-14$} & 82\relgaincompact{$+1$} & 86\relgaincompact{$+6$} & 83\relgaincompact{$+2$} & 77\rellosscompact{$-3$} & 71\rellosscompact{$-10$} & 79\rellosscompact{$-1$} & 87\relgaincompact{$+6$}\\
Stack Bowls Two & 92\relneutralcompact{$0$} & 98\relneutralcompact{$0$} & 92 & 98 & 97\relgaincompact{$+5$} & 95\rellosscompact{$-3$} & 94\relgaincompact{$+2$} & 96\rellosscompact{$-2$} & 90\rellosscompact{$-2$} & 98\relneutralcompact{$0$} & 94\relgaincompact{$+2$} & 98\relneutralcompact{$0$} & 95\relgaincompact{$+3$} & 96\rellosscompact{$-2$} & 98\relgaincompact{$+6$} & 98\relneutralcompact{$0$}\\
Stamp Seal & 88\rellosscompact{$-2$} & 90\rellosscompact{$-4$} & 90 & 94 & 96\relgaincompact{$+6$} & 99\relgaincompact{$+5$} & 99\relgaincompact{$+9$} & 94\relneutralcompact{$0$} & 60\rellosscompact{$-30$} & 78\rellosscompact{$-16$} & 96\relgaincompact{$+6$} & 97\relgaincompact{$+3$} & 79\rellosscompact{$-11$} & 55\rellosscompact{$-39$} & 93\relgaincompact{$+3$} & 92\rellosscompact{$-2$}\\
Turn Switch & 57\rellosscompact{$-4$} & 64\relgaincompact{$+5$} & 61 & 59 & 73\relgaincompact{$+12$} & 72\relgaincompact{$+13$} & 59\rellosscompact{$-2$} & 74\relgaincompact{$+15$} & 66\relgaincompact{$+5$} & 66\relgaincompact{$+7$} & 44\rellosscompact{$-17$} & 45\rellosscompact{$-14$} & 62\relgaincompact{$+1$} & 54\rellosscompact{$-5$} & 84\relgaincompact{$+23$} & 78\relgaincompact{$+19$}\\
\midrule
Average & \textbf{91.48\rellosscompact{$-0.40$}} & \textbf{91.06\rellosscompact{$-0.72$}} & 91.88 & 91.78 & 90.84\rellosscompact{$-1.04$} & 90.32\rellosscompact{$-1.46$} & 91.16\rellosscompact{$-0.72$} & 91.34\rellosscompact{$-0.44$} & 82.76\rellosscompact{$-9.12$} & 84.80\rellosscompact{$-6.98$} & 92.90\relgaincompact{$+1.02$} & 91.50\rellosscompact{$-0.28$} & 82.74\rellosscompact{$-9.14$} & 76.76\rellosscompact{$-15.02$} & 88.66\rellosscompact{$-3.22$} & 87.02\rellosscompact{$-4.76$}\\
\bottomrule
\end{tabular}%
}
\caption{Complete per-task RoboTwin comparison. All entries are success rates
(\%). Small signed values are percentage-point differences from FastWAM in the same task and condition (blue: better; red: worse; gray: tied). C and R denote clean and randomized evaluation. FastWAM variants and
published baselines are reproduced from Table~3 of FastWAM
\citep{yuan2026fastwam}.}
\label{tab:robotwin-per-task}
\end{table}

\end{document}